\documentclass[lettersize,journal]{IEEEtran}
\usepackage{amsmath,amsfonts}
\usepackage{algorithmic}
\usepackage{algorithm}
\usepackage{array}
\usepackage[caption=false,font=normalsize,labelfont=sf,textfont=sf]{subfig}
\usepackage{textcomp}
\usepackage{stfloats}
\usepackage{url}
\usepackage{verbatim}
\usepackage{graphicx}
\usepackage{cite}
\usepackage{booktabs}
\usepackage[table]{xcolor}
\usepackage{adjustbox}
\definecolor{oursbg}{RGB}{250,208,220}  
\definecolor{prevbg}{RGB}{253,232,238}  
\newcommand{\pmstd}[1]{{\tiny$\pm$#1}}

\newif\ifarxiv
\arxivtrue

\begin{document}

\bstctlcite{IEEEexample:BSTcontrol}

\title{AdaBAT: Scene-Adaptive Behavior-Aware Temporal--Visual Modeling for Generalizable Long-Term Viewport Prediction in 360\textdegree{} Videos}

\author{Peiyang~Chen,~\IEEEmembership{Student~Member,~IEEE,} Huadi~Zhu, Dong~Yang,~\IEEEmembership{Student~Member,~IEEE,} Wei~Li, Yue~Wang,~\IEEEmembership{Senior~Member,~IEEE,} Zhipeng~Cai,~\IEEEmembership{Fellow,~IEEE,} and~Yingshu~Li,~\IEEEmembership{Fellow,~IEEE}%
\thanks{This work has been submitted to the IEEE for possible publication. Copyright may be transferred without notice, after which this version may no longer be accessible.}%
\thanks{This work was supported in part by the National Science Foundation under Grants 2416872, 2315596, 2244219, 2146497, 2551417, and 2548961. A preliminary version of this work was presented at the 34th ACM International Conference on Multimedia (MM~'26), Rio de Janeiro, Brazil, November 2026 [DOI: 10.1145/3767308.3835420]. (Corresponding author: Yingshu Li.)}%
\thanks{The authors are with the Department of Computer Science, Georgia State University, Atlanta, GA 30303 USA (e-mail: pchen15@student.gsu.edu; hzhu17@gsu.edu; dyang26@student.gsu.edu; wli28@gsu.edu; ywang182@gsu.edu; zcai@gsu.edu; yili@gsu.edu).}}

\ifarxiv
  \markboth{Preprint submitted to IEEE TCSVT}%
  {Chen \MakeLowercase{\textit{et al.}}: AdaBAT: Scene-Adaptive Behavior-Aware Temporal--Visual Modeling for Generalizable Long-Term Viewport Prediction in 360\textdegree{} Videos}
\fi

\maketitle

\begin{abstract}
Long-term viewport prediction is essential for improving the transmission efficiency and viewing experience of 360\textdegree{} video. However, existing methods rely heavily on the training scenes and degrade dramatically on new videos and datasets. Removing this reliance, in turn, typically sacrifices accuracy on seen videos. To resolve this trade-off, this paper proposes AdaBAT, a scene-adaptive and generalizable method for long-term viewport prediction. Specifically, AdaBAT learns transferable head--eye behavioral patterns and exploits scene position information only in familiar scenes. At the representation level, viewer-centric coordinates decouple behavior and content modeling from absolute scene positions. A Preference Graph Encoder and a Physics-Inspired Behavior-Modulated Visual Attention module then characterize user preferences and visual attention, respectively. At the decision level, a Content Familiarity Estimator measures content familiarity without supervision. Guided by this familiarity and the prediction horizon, an Adaptive Prediction Head fuses predictions made in relative and absolute coordinates. For unfamiliar scenes, it further determines the final output by maximizing the expected viewport overlap. Comprehensive evaluations show that AdaBAT outperforms seven representative methods in long-term accuracy under unseen-video and cross-dataset settings. Meanwhile, it maintains its accuracy on seen videos and delivers real-time inference. Ablation studies further verify the effectiveness of each module.

Code is available at \url{https://github.com/cpyaa-sys/AdaBAT}.
\end{abstract}


\section{Introduction}
\label{sec:introduction}

\IEEEPARstart{V}{irtual} reality (VR) provides a new paradigm for presenting and interacting with multimedia content~\cite{wang2025immersive,zhu2024bere}. As its most representative video type, 360\textdegree{} video lets users freely choose their viewing direction and has been widely adopted in VR streaming services~\cite{yaqoob2020survey}. However, it requires several times the bitrate of a conventional video, while the user watches only a local viewport at any moment~\cite{yaqoob2020survey,gao2024starvp}. Viewport prediction has thus become indispensable to 360\textdegree{} video streaming, and both transmission efficiency and user experience depend on its accuracy~\cite{gao2024starvp,zhang2025optimizing}.

Existing studies have successively exploited head motion~\cite{sidhu2024lcr360,vandamme2022machine}, video content~\cite{gao2024starvp,li2023spherical,nguyen2018attention,rondon2022track}, and eye movements~\cite{zhang2023tile} to improve prediction accuracy. Our previous work, BAT-VP~\cite{chen2026batvp}, further combines the latter two through user-level saliency maps and head--eye soft alignment. Despite these advances, existing methods primarily focus on improving prediction accuracy on videos seen during training, leaving their generalization to unseen videos largely underexplored.

Such generalization is critical in practice, as a deployed model often has to predict on new videos and even on new datasets~\cite{wu2024netllm,zhou2025multiscale}. Several representative methods, including BAT-VP, degrade markedly in these settings. One potential cause of this generalization gap is an excessive reliance on where users tend to look in each training video. Since users watching the same video often attend to similar regions~\cite{ban2018cub360,nasrabadi2020clustering}, models trained in absolute panoramic coordinates~\cite{li2026scanpath} may memorize these regions. Such scene position information acts as a shortcut~\cite{geirhos2020shortcut} rather than a transferable behavioral pattern. It can improve prediction accuracy on seen videos but becomes unreliable on unseen ones. Li et al.~\cite{li2026scanpath} avoid this shortcut with viewpoint-relative inputs, but they use only the content within the viewport and lose accuracy on seen videos. A fundamental question is therefore how a model can generalize to unseen videos while preserving the benefits of scene position information on seen videos.

To generalize, a model can rely on head-movement dynamics and head--eye coordination, which originate from the users themselves~\cite{rondon2021hemog,sidenmark2019eye,jin2022where}. These cues are independent of scene positions and thus transfer to unseen videos. Video content also remains essential for long-term prediction, as long as it is confined to the range that the head can reach. Scene position information should not be discarded either, since it is still reliable on seen videos. Yet whether a video has been seen is usually unknown in practice, and a binary seen-or-unseen label cannot reflect this reliability. A model therefore needs to estimate content familiarity automatically and adapt its reliance on scene position information accordingly.
 
To address these challenges, a preliminary study on three head--eye datasets~\cite{david2018dataset,bernal2023dsav360,jin2022where} verifies that head-movement dynamics and head--eye coordination share common patterns across datasets. By systematically redesigning BAT-VP, we then propose AdaBAT, a scene-adaptive and generalizable method for long-term viewport prediction. Specifically, viewer-centric coordinates and a Preference Graph Encoder (PGE) decouple behavioral patterns and user preferences from specific scenes. Furthermore, the head can hardly reach every salient region within the prediction horizon. A Physics-Inspired Behavior-Modulated Visual Attention (PI-BMVA) module thus estimates the reachable range with a physical model of head movements and suppresses saliency beyond it. Next, a Content Familiarity Estimator (CFE) measures content familiarity without supervision and gates scene position information. Guided by this familiarity and the prediction horizon, an Adaptive Prediction Head (APH) fuses predictions in relative and absolute coordinates. In unseen scenes, it further selects the output that maximizes the expected viewport overlap. The main contributions are as follows.
 
\begin{itemize}
\item We conduct a systematic preliminary study on three public head--eye datasets. It traces the limited generalization of existing methods to the memorization of absolute scene positions and quantifies transferable behavioral patterns.
\item Based on these findings, we propose AdaBAT, a scene-adaptive method for generalizable long-term viewport prediction. It learns these patterns in viewer-centric coordinates and confines saliency to the reachable range with PI-BMVA. With CFE and APH, it adapts its reliance on scene position information to content familiarity.
\item Comprehensive comparison experiments with seven representative methods show that AdaBAT achieves the best long-term accuracy on unseen videos and across datasets while maintaining seen-video accuracy. Detailed ablation studies further verify the role of each module.
\end{itemize}

\section{Related Work}
\label{sec:related}

\subsection{Viewport Prediction in 360\textdegree{} Videos}
\label{subsec:rw_viewport}

As the basis of viewport-adaptive streaming, viewport prediction for 360\textdegree{} video has been widely studied~\cite{yaqoob2020survey,gao2024starvp}. Trajectory-based methods rely solely on the head trajectories of the target user~\cite{sidhu2024lcr360,vandamme2022machine} or of other users watching the same video~\cite{chen2021sparkle,ban2018cub360,nasrabadi2020clustering}. They are accurate in the short term, but their long-term errors increase markedly as video content pulls the view away from the inertial trajectory~\cite{gao2024starvp,rondon2022track}. Video content has therefore been introduced into viewport prediction~\cite{nguyen2018attention,xu2018gaze}. On this basis, subsequent studies have addressed spherical projection distortion~\cite{li2023spherical,wu2020spherical}, efficiency on mobile devices~\cite{zhang2025optimizing}, and tile partitioning~\cite{adhuran2024efficient}. Some researchers further improve trajectory representation and modality fusion through multi-scale trajectory modeling, content-aware fusion, multimodal Transformers, and spatiotemporal alignment~\cite{gao2024starvp,zhang2023tile,zhou2025multiscale,chopra2021parima,guo2024proposal,rondon2022track}.

Beyond video content, eye movements also provide important cues. They are correlated with head movements and usually reveal attention shifts earlier~\cite{sidenmark2019eye,jin2022where}. Several public head--eye datasets~\cite{david2018dataset,bernal2023dsav360,jin2022where,xu2024panonut360} have laid the foundation for joint head--eye modeling. Yet existing methods~\cite{zhang2023tile} simply fuse eye movements as an additional modality without modeling the temporal offset between the two sequences. Therefore, our previous work, BAT-VP~\cite{chen2026batvp}, exploits the early cues of eye movements through head--eye soft alignment.

\subsection{Saliency-Guided Viewport Prediction}
\label{subsec:rw_saliency}

Saliency models predict the regions of a video that attract visual attention~\cite{zhu2022viewing,zhang2018saliency,yun2022panoramic}. Their saliency maps are widely used in immersive video streaming and compression~\cite{baek2020sali360,ozcinar2019visual}, and as the visual prior for long-term viewport prediction~\cite{gao2024starvp,li2023spherical,nguyen2018attention,rondon2022track}. However, these maps characterize the attention of the user population rather than that of a specific user. Qiao et al.~\cite{qiao2021viewport} made saliency prediction depend on the viewport position, yet the output is still a population-level map. By contrast, BAT-VP~\cite{chen2026batvp} modulates the saliency map with the user's historical behavior to obtain a user-level saliency map.

Beyond serving as a visual prior, content information such as saliency also acts as the driving term in physical models of attention shifts. Boccignone and Ferraro~\cite{boccignone2004modelling} model gaze shifts as a random walk in a saliency field. Zanca et al.~\cite{zanca2020gravitational} model them as the motion of a point mass in a gravitational field induced by content. HeMoG~\cite{rondon2021hemog} extends the gravitational model to head-movement prediction in 360\textdegree{} video. These models are physically interpretable but have only a few parameters and no capacity for representation learning. Therefore, their accuracy is limited by saliency quality and parameter settings~\cite{rondon2021hemog}.

\subsection{Generalization of Viewport Prediction Models}
\label{subsec:rw_generalization}

As streaming platforms keep updating their content, a prediction model has to generalize to unseen videos and datasets. Yet on unseen videos, several models that fuse video content fail to outperform a baseline using only past positions~\cite{rondon2022track,rondon2020unified}. Moreover, learning-based models generalize poorly to unseen data distributions~\cite{wu2024netllm}. Such poor generalization is typically caused by shortcuts, which are cues that hold only in the training data~\cite{geirhos2020shortcut}. For viewport prediction, the frequently viewed positions of the training videos are such a shortcut. Most methods represent their inputs in absolute panoramic coordinates~\cite{li2026scanpath} and can thus easily memorize these positions.

To avoid this shortcut, SPath~\cite{li2026scanpath} represents its inputs relative to the current viewpoint. \mbox{EMD-ML}~\cite{zhou2025multiscale} predicts from the user's own trajectory alone and also generalizes across datasets. However, both give up the panoramic content and scene position information, losing accuracy on seen videos. Overall, existing methods either rely on this information or discard it, so none is both accurate on seen videos and generalizable to unseen ones. How to adjust this reliance according to content familiarity remains unexplored.

\begin{figure*}[!t]
\centering
\subfloat[]{\includegraphics[height=0.193\textwidth]{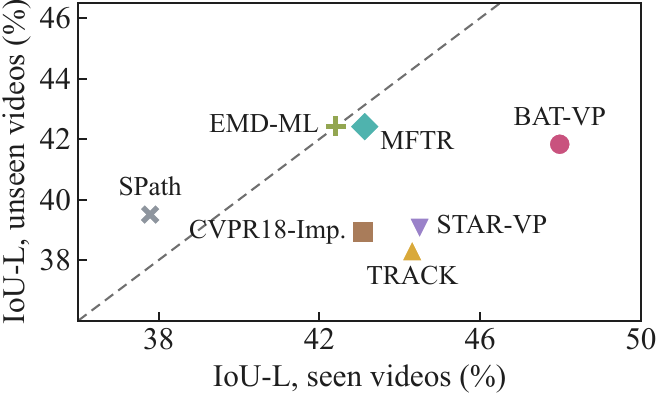}\label{fig:prior_cause_a}}\hfil
\subfloat[]{\includegraphics[trim=0 -18.53bp 0 0,height=0.193\textwidth]{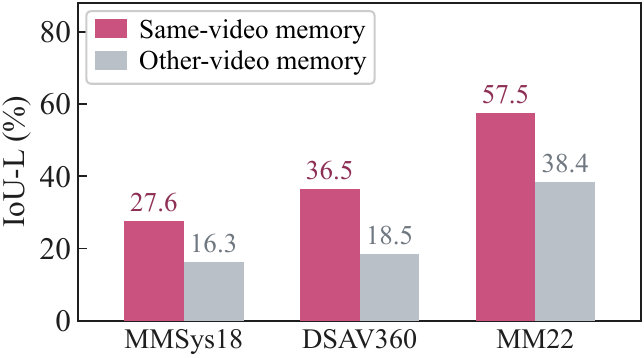}\label{fig:prior_cause_b}}\hfil
\subfloat[]{\includegraphics[height=0.193\textwidth]{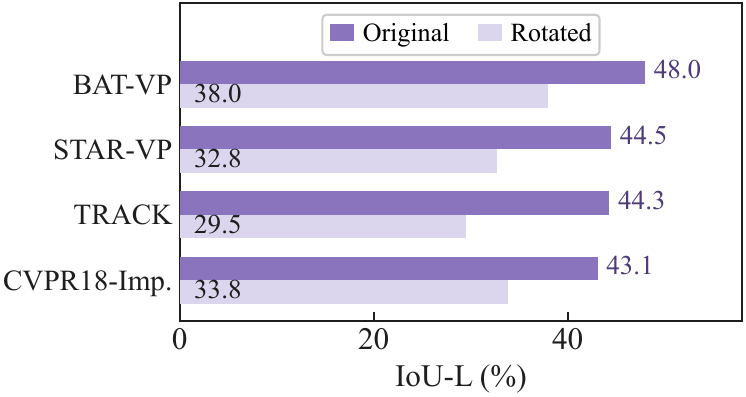}\label{fig:prior_cause_c}}
\caption{Causes of limited generalization. (a) IoU-L on seen and unseen videos. (b) Position-only prediction. (c) Rotation of test samples by 180\textdegree{}.}
\label{fig:prior_cause}
\end{figure*}

\section{Preliminary Study}
\label{sec:preliminary}

\subsection{Causes of Limited Generalization}
\label{subsec:prior_cause}

To systematically analyze the degradation on unseen videos, seven representative methods are compared on MMSys18~\cite{david2018dataset}, DSAV360~\cite{bernal2023dsav360}, and MM22~\cite{jin2022where}. Accuracy is the Long-term Intersection over Union (\mbox{IoU-L}) averaged over 2~s to 5~s.

As shown in Fig.~\ref{fig:prior_cause}(a), BAT-VP~\cite{chen2026batvp}, TRACK~\cite{rondon2022track}, \mbox{STAR-VP}~\cite{gao2024starvp}, and CVPR18-Imp.~\cite{rondon2022track,xu2018gaze} suffer a relative drop of 9.65\% to 13.52\% in \mbox{IoU-L} on unseen videos. By contrast, \mbox{EMD-ML}~\cite{zhou2025multiscale} and SPath~\cite{li2026scanpath} remain stable, but are less accurate on seen videos. To investigate the degradation, we evaluate a position-only predictor that outputs the position most viewed by training users at the same moment of the video. As shown in Fig.~\ref{fig:prior_cause}(b), its \mbox{IoU-L} on seen videos is already close to that of existing methods. However, when the positions are taken from other videos, the relative drop reaches 33.22\% to 49.32\%. Thus, the viewing positions of a video are highly concentrated but not transferable. To test the reliance on absolute scene positions, each test sample is further rotated as a whole by 180\textdegree{} around the vertical axis. As shown in Fig.~\ref{fig:prior_cause}(c), the four methods with marked degradation then lose 20.83\% to 33.41\% of their \mbox{IoU-L} on seen videos.

These results show that the advantage of existing methods on seen videos largely comes from memorizing absolute scene positions, which limits their generalization. However, scene position information remains beneficial on seen videos. Therefore, the key to improving generalization is to adjust the reliance on it according to the familiarity of the scene.

\subsection{Transferable Behavioral Patterns}
\label{subsec:prior_patterns}

\begin{figure}[!t]
\centering
\subfloat[]{\includegraphics[height=0.395\linewidth]{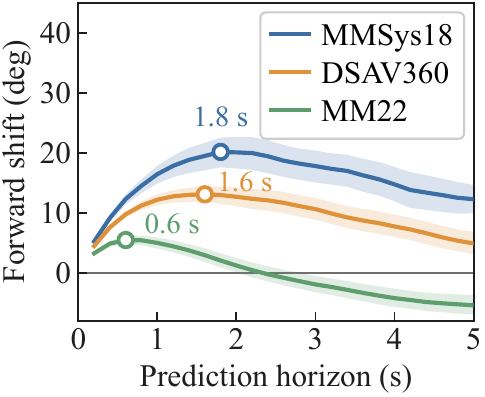}\label{fig:prior_dynamics_a}}\hfil
\subfloat[]{\includegraphics[height=0.395\linewidth]{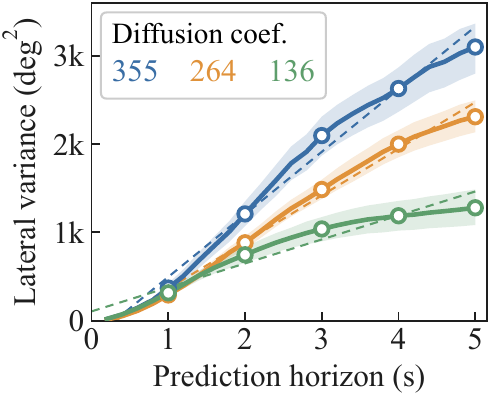}\label{fig:prior_dynamics_b}}
\caption{Head-movement dynamics on the three datasets. (a) Forward displacement. (b) Lateral variance.}
\label{fig:prior_dynamics}
\end{figure}

\begin{figure*}[!t]
\centering
\subfloat[]{\includegraphics[height=0.193\textwidth]{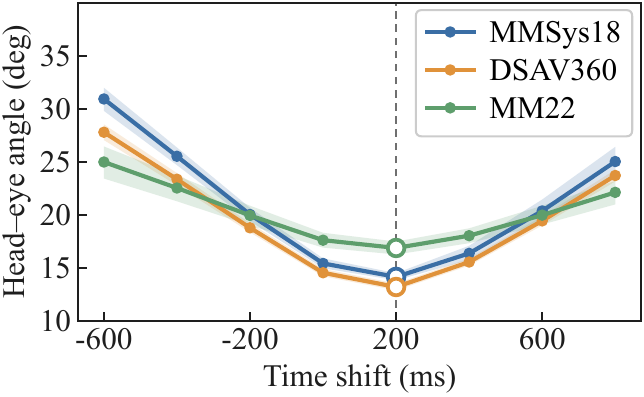}\label{fig:prior_headeye_a}}\hfil
\subfloat[]{\includegraphics[height=0.193\textwidth]{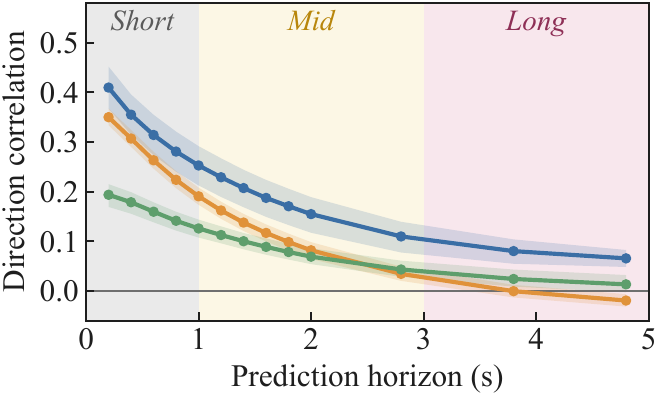}\label{fig:prior_headeye_b}}\hfil
\subfloat[]{\includegraphics[height=0.193\textwidth]{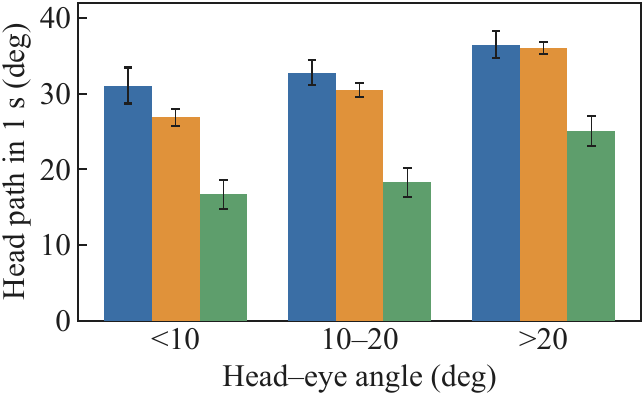}\label{fig:prior_headeye_c}}
\caption{Head--eye coordination on the three datasets. (a) Head--eye angle under time shifts. (b) Direction correlation. (c) Head rotation within 1~s.}
\label{fig:prior_headeye}
\end{figure*}

\begin{figure*}[!t]
\centering
\includegraphics[width=\textwidth]{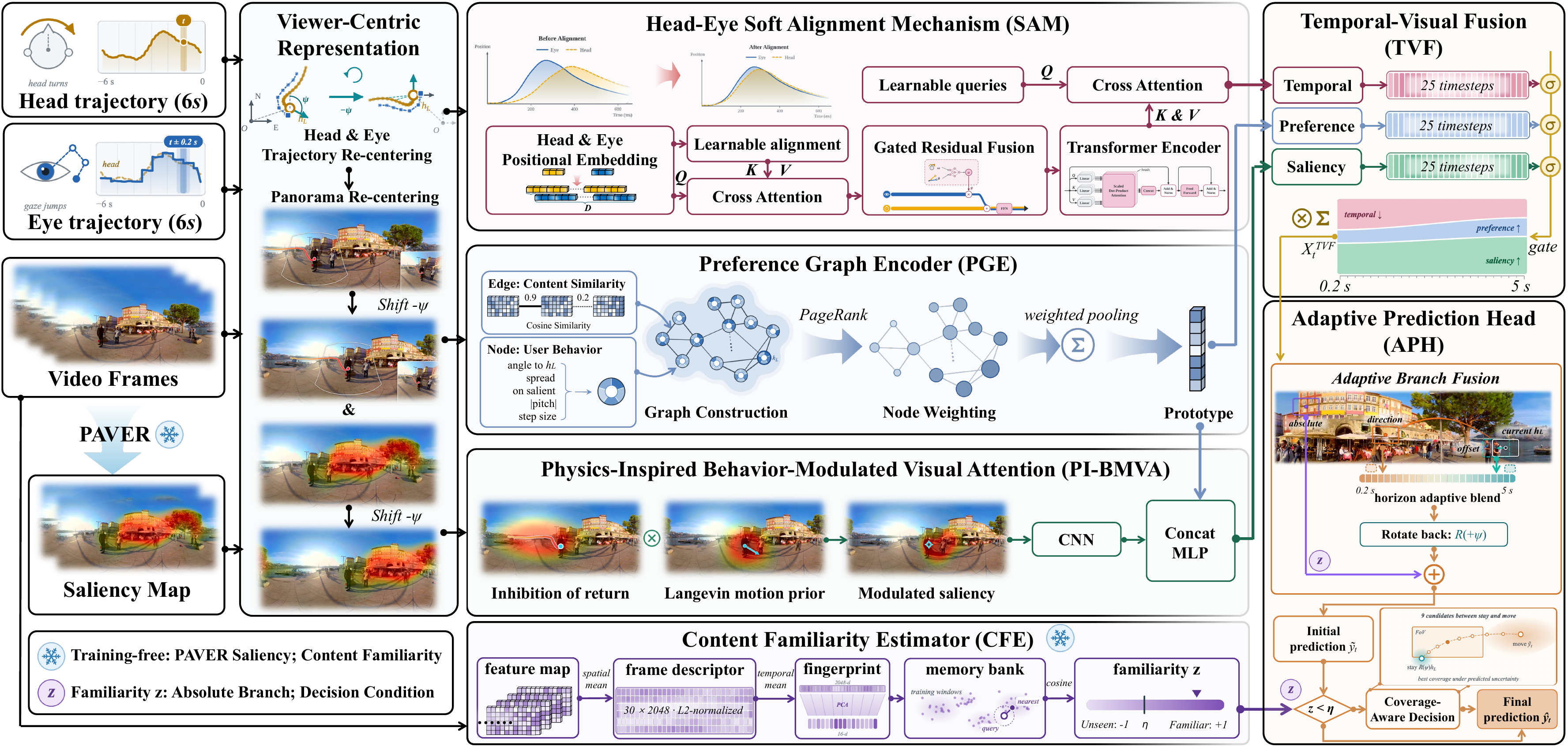}
\caption{Overall framework of AdaBAT.}
\label{fig:framework}
\end{figure*}

To verify that the physical laws of head movements~\cite{rondon2021hemog} and head--eye coordination~\cite{sidenmark2019eye,jin2022where} hold across datasets, both are analyzed on the three datasets. For head movements, the future head displacement is decomposed into forward and lateral components relative to the current head-movement direction. As shown in Fig.~\ref{fig:prior_dynamics}(a), the forward displacement first increases by inertia and then falls back on all three datasets. However, its peak time differs across datasets, ranging from 0.6~s to 1.8~s. The lateral displacement is symmetric between the two sides, so its variance reflects the reachable range of the head. As shown in Fig.~\ref{fig:prior_dynamics}(b), this variance grows almost linearly with the prediction horizon on all datasets. Accordingly, the reachable range keeps expanding by random diffusion. Affected by the head-movement speed, the diffusion coefficient differs considerably across datasets.

For head--eye coordination, the analysis in our previous work~\cite{chen2026batvp} is extended to the three datasets. As shown in Fig.~\ref{fig:prior_headeye}(a), the head--eye angle on all three datasets is smallest when head movements lag behind eye movements by about 200~ms. This consistent lead provides early cues for viewport prediction. However, Fig.~\ref{fig:prior_headeye}(b) shows that these cues weaken substantially as the horizon extends. In Fig.~\ref{fig:prior_headeye}(c), a larger head--eye angle is followed by a larger head rotation within 1~s.

These patterns are consistent in form across datasets and thus provide a basis for generalization. However, the motion trend and the reachable range vary in strength with the head-movement speed, so fixed parameters can hardly describe them. Moreover, the cues from inertia and eye movements weaken with the horizon, whereas the reachable range keeps expanding. As a result, behavioral cues constrain rather than determine the long-term viewport position, which depends on the video content within this range. Therefore, the key to learning these patterns is to characterize the motion trend and the reachable range by the physical laws of head movements.

\section{Proposed Method}
\label{sec:method}

\subsection{Problem Definition and Overall Framework}
\label{subsec:overview}

\subsubsection{Problem Definition}
Viewport prediction estimates the future viewport directions of a user from the historical viewing behavior and the video content. Let $L$ and $P$ denote the history length and the prediction length. The viewing behavior consists of the head trajectory $\mathbf{H}_{1:L}=\{\mathbf{h}_i\}_{i=1}^{L}$ and the eye trajectory $\mathbf{E}_{1:L}=\{\mathbf{e}_i\}_{i=1}^{L}$. Here, the head orientation $\mathbf{h}_i$ and the gaze direction $\mathbf{e}_i$ at the $i$-th historical time step are unit vectors on the unit sphere $\mathbb{S}^2$. The video content includes the viewport content features $\mathbf{F}_{1:L}=\{\mathbf{f}_i\}_{i=1}^{L}$ and the panoramic saliency maps $\mathbf{S}_t\in\mathbb{R}^{H\times W}$, where $t\in\{1,\dots,P\}$ indexes the future time steps. Here, $\mathbf{f}_i$ is the content feature of the $i$-th historical viewport, and $H\times W$ is the map resolution. Given these inputs, the model predicts the viewport direction $\hat{\mathbf{y}}_t\in\mathbb{S}^2$ at each future time step. It should be as close as possible to the ground-truth head orientation $\mathbf{y}_t\in\mathbb{S}^2$.

\subsubsection{Overall Framework}
As shown in Fig.~\ref{fig:framework}, AdaBAT first transforms the trajectories and saliency maps into viewer-centric coordinates defined by the current head orientation $\mathbf{h}_L$. This removes the absolute scene positions that a model tends to memorize. Since such positions remain useful in familiar scenes, CFE measures the content familiarity $z$ without supervision. The Head--Eye Soft Alignment Mechanism (SAM) then encodes head-movement inertia and the early cues of eye movements into a motion representation $\mathbf{X}^{\mathrm{SAM}}$. PGE extracts a preference prototype $\mathbf{X}^{\mathrm{PGE}}$ from how the user watches rather than what is watched. Meanwhile, PI-BMVA constrains the saliency map $\mathbf{S}_t$ to the reachable range with a physics-inspired motion prior, yielding a visual representation $\mathbf{X}_t^{\mathrm{PI\text{-}BMVA}}$. The Temporal--Visual Fusion (TVF) module then fuses the three into a representation $\mathbf{X}_t^{\mathrm{TVF}}$ with horizon-dependent weights. Finally, APH decodes it in relative and absolute coordinates and fuses the predictions into an initial prediction $\tilde{\mathbf{y}}_t$, guided by the prediction horizon and $z$. In unseen scenes, where errors are larger, it determines the final prediction $\hat{\mathbf{y}}_t$ by maximizing the expected viewport overlap.

\subsection{Viewer-Centric Representation}
\label{subsec:representation}

To remove absolute scene positions, the trajectories and the saliency maps are transformed into viewer-centric coordinates referenced to $\mathbf{h}_L$. Let $\psi$ denote the azimuth of $\mathbf{h}_L$ and $\mathbf{R}(\theta)$ the rotation matrix of angle $\theta$ around the vertical axis. The trajectories are transformed as \mbox{$\mathbf{h}_i\leftarrow\mathbf{R}(-\psi)\mathbf{h}_i$} and \mbox{$\mathbf{e}_i\leftarrow\mathbf{R}(-\psi)\mathbf{e}_i$}. Under the equirectangular projection, this rotation equals a circular shift along the longitude, so each saliency map $\mathbf{S}_t$ is circularly shifted by $-\psi$. Acting only on the azimuth, the transformation preserves the saliency distribution over the panorama and the pitch angles, whose physical meaning is fixed by gravity. As a result, the transformed inputs remain unchanged under any rotation of the scene around the vertical axis. The learning of behavioral patterns is thus structurally decoupled from absolute scene positions.

\subsection{Content Familiarity Estimator}
\label{subsec:cfe}

Exploiting scene position information only in seen scenes requires knowing whether the current scene has been seen, yet no such label is available in practice. Nevertheless, the video content of a seen scene must have appeared in the training set. Therefore, CFE measures the similarity between the current and the training content, inspired by out-of-distribution detection based on feature nearest neighbors~\cite{sun2022ood}. Specifically, the panoramic feature map at the $i$-th historical time step is spatially averaged and L2-normalized into a frame descriptor $\bar{\mathbf{f}}_i$. The content fingerprint is then defined as
\begin{equation}
\mathbf{u}=\mathbf{V}^{\top}\Big(\frac{1}{L}\sum_{i=1}^{L}\bar{\mathbf{f}}_i-\boldsymbol{\mu}\Big),
\label{eq:fingerprint}
\end{equation}
where $\mathbf{V}$ and $\boldsymbol{\mu}$ are the projection matrix and the mean of principal component analysis. The fingerprints of all $L$-frame windows in the training videos form a memory bank $\mathcal{M}$, in which a seen scene has a close neighbor. Accordingly, the raw familiarity is the similarity between $\mathbf{u}$ and its nearest neighbor,
\begin{equation}
\phi=\max_{\mathbf{u}'\in\mathcal{M}}\cos(\mathbf{u},\mathbf{u}'),
\label{eq:raw_familiarity}
\end{equation}
where $\cos(\cdot,\cdot)$ is the cosine similarity. To unify its scale across training sets, $\phi$ is standardized into the content familiarity
\begin{equation}
z=\frac{2\phi-\phi_{+}-\phi_{-}}{\phi_{+}-\phi_{-}},
\label{eq:familiarity}
\end{equation}
where $\phi_{+}$ and $\phi_{-}$ are two reference medians of $\phi$. They are computed over the training samples with the video of each sample included in and excluded from the memory bank, respectively. Familiar and unseen scenes thus correspond to $z=1$ and $z=-1$. All quantities are obtained offline from the training set, so CFE has no learnable parameters. In APH, $z$ weights the prediction in scene coordinates and triggers the decision for unseen scenes when it falls below a threshold $\eta$.

\subsection{Head--Eye Soft Alignment Mechanism}
\label{subsec:sam}

\begin{figure}[!t]
\centering
\includegraphics[width=\linewidth]{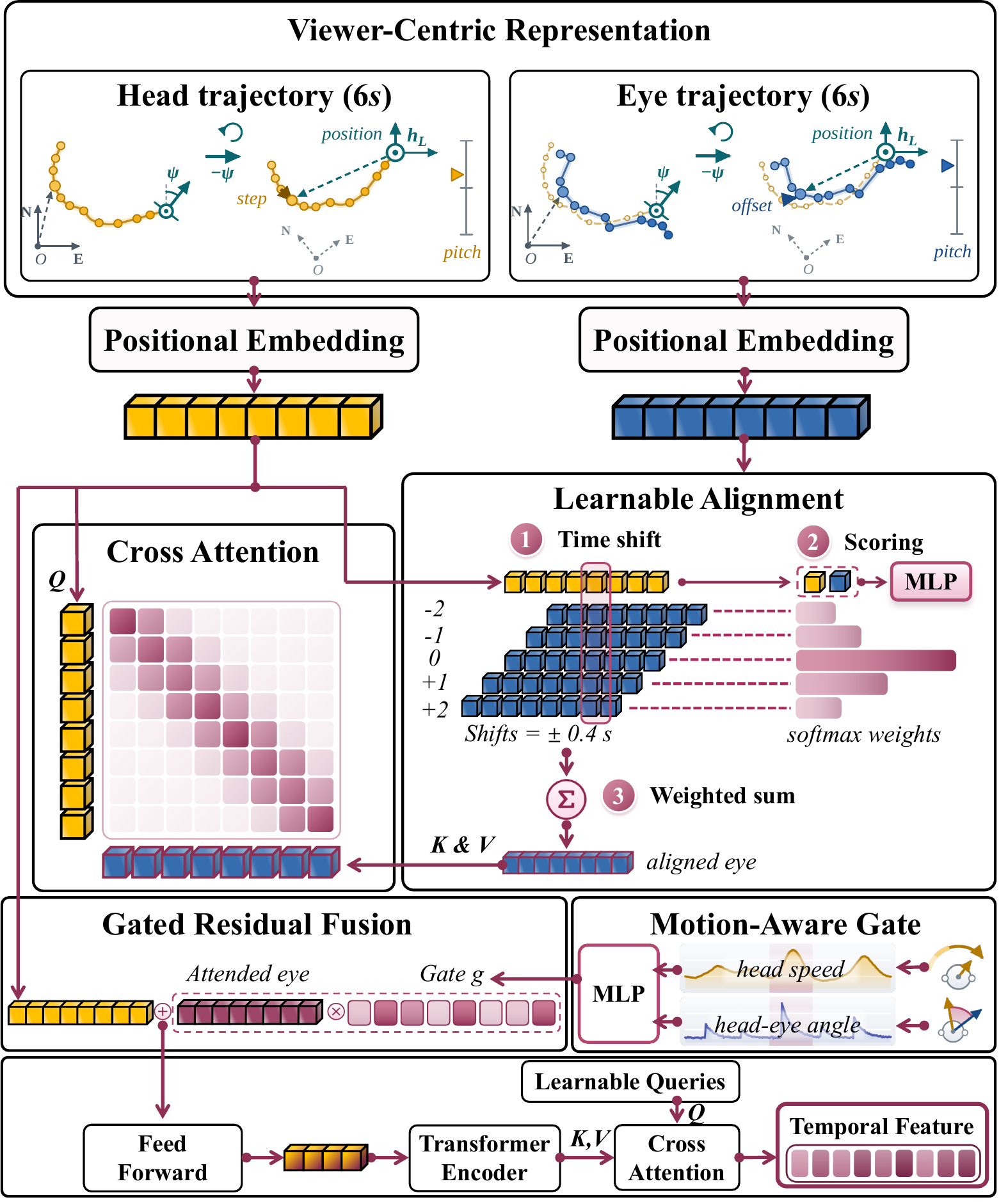}
\caption{Structure of SAM.}
\label{fig:sam}
\end{figure}

The preliminary study shows that eye movements lead head movements, yet their temporal offset varies dynamically. Direct fusion would thus introduce temporal misalignment. As no label of this offset is available, SAM (as shown in Fig.~\ref{fig:sam}) infers it per time step from how well the two modalities match.

A linear projection and positional embedding map the trajectories into head-movement embeddings $\mathbf{x}_i^{\mathrm{h}}$ and eye-movement embeddings $\mathbf{x}_i^{\mathrm{e}}$. In the learnable alignment, each offset $s$ in a set $\mathcal{S}$ within $\pm0.4$~s gives a shifted candidate $\mathbf{x}_{(s),i}^{\mathrm{e}}$. An MLP $f_{\mathrm{align}}$ scores it against the head movement as $a_{s,i}=f_{\mathrm{align}}([\mathbf{x}_i^{\mathrm{h}};\mathbf{x}_{(s),i}^{\mathrm{e}}])$, where $[\cdot;\cdot]$ is concatenation. The Softmax weights $w_{s,i}$ of the scores softly select the offset per time step and give the aligned eye-movement representation
\begin{equation}
\tilde{\mathbf{x}}_i^{\mathrm{e}}=\sum_{s\in\mathcal{S}}w_{s,i}\,\mathbf{x}_{(s),i}^{\mathrm{e}},\qquad w_{s,i}=\frac{\exp(a_{s,i})}{\sum_{s'\in\mathcal{S}}\exp(a_{s',i})},
\label{eq:sam_align}
\end{equation}
where $s'$ runs over $\mathcal{S}$. Since the viewport follows the head, eye movements should supplement rather than replace head movements. Thus, cross-attention with $\mathbf{x}_i^{\mathrm{h}}$ as queries and $\tilde{\mathbf{x}}_i^{\mathrm{e}}$ as keys and values retrieves the attended eye-movement feature $\hat{\mathbf{x}}_i^{\mathrm{e}}$. Since a larger head--eye angle is followed by a larger head rotation, its injection is controlled by a motion-aware gate $g_i$. An MLP generates this gate from the head angular velocity and the head--eye angle. Gated residual fusion gives the motion embedding \mbox{$\mathbf{x}_i=\mathrm{FFN}(\mathbf{x}_i^{\mathrm{h}}+g_i\hat{\mathbf{x}}_i^{\mathrm{e}})$} with a feed-forward layer $\mathrm{FFN}(\cdot)$. Finally, a Transformer encoder models their temporal dependencies, and $P$ learnable queries decode them by cross-attention into the motion representation $\mathbf{X}^{\mathrm{SAM}}$.

\subsection{Preference Graph Encoder}
\label{subsec:pge}

As the prediction horizon extends, the viewport is increasingly influenced by user preferences. BAT-VP~\cite{chen2026batvp} extracts a preference prototype from a graph built on the visual features of historical viewports. However, these features contain scene-specific content and can hardly be transferred to unseen videos. Therefore, PGE describes each node by behavioral features and retains the visual features only to connect the nodes.

The graph takes the $L$ historical time steps as its nodes. As the final viewing position depends on the content that attracts the user, the node attribute $\mathbf{b}_i$ covers three aspects with five features. The reliance on content is measured by the saliency quantile of the viewport position in the corresponding frame. The manner of spatial exploration is measured by $\angle(\mathbf{h}_i,\mathbf{h}_L)$, the mean angle between $\mathbf{h}_i$ and the other head orientations, and the absolute pitch angle. Here, $\angle(\cdot,\cdot)$ denotes the angle between two directions. These three reflect the tendency to revisit viewed regions, the dispersion of viewing directions, and the deviation from the equator. The level of motion activity is measured by $\angle(\mathbf{h}_i,\mathbf{h}_{i-1})$, which corresponds to the size of the reachable range. All five are relative quantities independent of the scene, so the preferences transfer to unseen scenes.

The edges connect nodes with similar viewport content, so a well-connected node corresponds to content that recurs in the viewing history. The adjacency matrix $\mathbf{A}=[A_{ij}]$ is
\begin{equation}
A_{ij}=\begin{cases}\cos(\mathbf{f}_i,\mathbf{f}_j), & j\in\mathcal{N}_K(i)\ \text{or}\ i\in\mathcal{N}_K(j),\\ 0, & \text{otherwise},\end{cases}
\label{eq:pge_adj}
\end{equation}
where $\mathcal{N}_K(i)$ contains the $K$ nodes most similar to node $i$. To emphasize such representative nodes, PGE estimates the centrality scores $\mathbf{r}$ with PageRank~\cite{page1999pagerank}. A temporal weight vector $\boldsymbol{\tau}$ further emphasizes the behavior close to the current moment. The two are combined into the node weight vector
\begin{equation}
\boldsymbol{\alpha}=\mathrm{Softmax}\big(\beta_1\hat{\mathbf{r}}+\beta_2\hat{\boldsymbol{\tau}}\big),
\label{eq:pge_weight}
\end{equation}
where $\hat{\mathbf{r}}$ and $\hat{\boldsymbol{\tau}}$ are the standardized logarithms of $\mathbf{r}$ and $\boldsymbol{\tau}$, and $\beta_1$ and $\beta_2$ are learnable scaling coefficients. The prototype is obtained by weighted pooling of the node attributes as
\begin{equation}
\mathbf{X}^{\mathrm{PGE}}=f_{\mathrm{out}}\bigg(\bigg[\sum_{i=1}^{L}\alpha_i\,f_{\mathrm{node}}(\mathbf{b}_i);\mathbf{q}\bigg]\bigg),
\label{eq:pge_proto}
\end{equation}
where $f_{\mathrm{node}}$ and $f_{\mathrm{out}}$ are MLPs, and $\mathbf{q}$ holds graph statistics.

\subsection{Physics-Inspired Behavior-Modulated Visual Attention}
\label{subsec:pibmva}

To make generic saliency maps user-specific, BAT-VP~\cite{chen2026batvp} modulates them with three terms, namely inhibition of return (IoR), directional enhancement, and spatial decay. However, the directional and spatial terms can hardly describe the motion trend and the reachable range, whose physical laws hold across datasets. Therefore, PI-BMVA replaces them with a motion prior derived from a Langevin model of head movements.

Short-term head movements are driven by inertia, whereas the long-term reachable range expands by random diffusion. These two effects correspond to the drift and stochastic terms of the Langevin equation~\cite{boccignone2004modelling}. Let $v$ denote the mean head angular velocity over the last 1~s and $\hat{\mathbf{v}}$ its unit direction on the tangent plane at $\mathbf{h}_L$. The head displacement $\boldsymbol{\delta}_t$ on this plane at the $t$-th future time step is modeled as
\begin{equation}
\dot{\boldsymbol{\delta}}_t=\dot{m}_t\,\hat{\mathbf{v}}+\sqrt{2\kappa}\,\boldsymbol{\xi}_t,
\label{eq:langevin}
\end{equation}
where the dot denotes the time derivative, $m_t$ is the expected displacement along $\hat{\mathbf{v}}$, $\kappa$ is the diffusion coefficient, and $\boldsymbol{\xi}_t$ is two-dimensional Gaussian white noise. Solving \eqref{eq:langevin} yields
\begin{equation}
\boldsymbol{\delta}_t\sim G\big(m_t\hat{\mathbf{v}},\,\sigma_t^2\mathbf{I}\big),\qquad \sigma_t^2=\sigma_0^2+2\kappa t,
\label{eq:langevin_sol}
\end{equation}
where $G(\cdot,\cdot)$ is the Gaussian distribution with the given mean and covariance, $\mathbf{I}$ is the identity matrix, and $\sigma_0^2$ is the initial variance. The mean thus gives the motion trend, and the variance gives the reachable range, whose linear growth agrees with the preliminary study. As the forward displacement declines after its peak, a transient term is added to the exponential decay of inertia, which gives
\begin{equation}
m_t=v\big(\rho_1 t\,e^{-t/T_{\mathrm{r}}}+\rho_2(1-e^{-t/T_{\mathrm{r}}})\big),
\label{eq:mean_disp}
\end{equation}
where $T_{\mathrm{r}}$ is the relaxation time, and $\rho_1$ and $\rho_2$ are parameters to be estimated. Since $m_t$ is proportional to $v$, the motion trend adapts to the head-movement speed.

However, the head is almost still when the user fixates on content of interest, so two latent states, namely staying and moving, are introduced. Marginalizing over them gives the motion prior, which is the probability density of the head turning to direction $\boldsymbol{\omega}$ at the $t$-th future time step,
\begin{equation}
\begin{aligned}
p_t(\boldsymbol{\omega})&=\pi_{\mathrm{s}}G\big(\mathbf{d}_{\boldsymbol{\omega}};\mathbf{0},\varsigma_t^2\mathbf{I}\big)+(1-\pi_{\mathrm{s}})G\big(\mathbf{d}_{\boldsymbol{\omega}};m_t\hat{\mathbf{v}},\boldsymbol{\Sigma}_t\big),\\
\boldsymbol{\Sigma}_t&=\sigma_t^2\mathbf{I}+(\rho_3vt)^2\hat{\mathbf{v}}\hat{\mathbf{v}}^{\top},
\end{aligned}
\label{eq:motion_prior}
\end{equation}
where $\mathbf{d}_{\boldsymbol{\omega}}$ is the coordinate of $\boldsymbol{\omega}$ on the tangent plane, $G(\mathbf{d};\cdot,\cdot)$ is the Gaussian density at $\mathbf{d}$, and $\varsigma_t^2$ is the displacement variance in the staying state. The stay probability $\pi_{\mathrm{s}}$ decreases as $v$ increases, and $\rho_3$ characterizes the uncertainty of the forward speed. All parameters are estimated by maximum likelihood on the training head trajectories and then fixed, so the prior is independent of specific scenes.

Besides head movements, the viewing history also shapes attention, as viewed regions are briefly suppressed~\cite{zanca2020gravitational}. This IoR is modeled by $\exp(\lambda_t^{\mathrm{IoR}}\mathbf{M})$, where $\mathbf{M}$ is the exploration intensity map of the head trajectory~\cite{chen2026batvp} and $\lambda_t^{\mathrm{IoR}}$ is learnable per future time step. By Bayes' rule, the motion prior and the IoR term act as the behavioral prior, and $\mathbf{S}_t$ as the content likelihood. The modulated saliency map is their product
\begin{equation}
\tilde{\mathbf{S}}_t=\mathrm{Norm}\big(\mathbf{S}_t\odot\exp(\lambda_t^{\mathrm{IoR}}\mathbf{M})\odot p_t^{\gamma}\big),
\label{eq:modulation}
\end{equation}
where $\odot$ and $\mathrm{Norm}(\cdot)$ denote element-wise multiplication and normalization. The prior $p_t$ is evaluated at each pixel direction, and the learnable exponent $\gamma$ adjusts its strength. With $\gamma=1$, \eqref{eq:modulation} is the standard Bayesian posterior, whereas a smaller $\gamma$ retains more content information. Users differ in their reliance on salient content. Thus, the visual representation also involves the preference prototype as \mbox{$\mathbf{X}_t^{\mathrm{PI\text{-}BMVA}}=f_{\mathrm{vis}}([f_{\mathrm{cnn}}(\tilde{\mathbf{S}}_t);\mathbf{X}^{\mathrm{PGE}}])$}, where $f_{\mathrm{cnn}}$ is a convolutional encoder and $f_{\mathrm{vis}}$ is an MLP.

\subsection{Temporal--Visual Fusion}
\label{subsec:tvf}

Since the motion cues weaken as the prediction horizon extends, fixed fusion weights can hardly serve both short-term and long-term prediction. Therefore, TVF generates a gating weight for each representation from the representation itself and the normalized horizon $t/P$. Let $\mathbf{X}_t^{k}$ denote representation $k\in\{\mathrm{SAM},\mathrm{PGE},\mathrm{PI\text{-}BMVA}\}$ at the $t$-th future time step, with $\mathbf{X}^{\mathrm{PGE}}$ shared by all steps. They are fused as
\begin{equation}
\begin{aligned}
\mathbf{X}_t^{\mathrm{TVF}}&=\sum_{k}\hat{g}_t^{k}\,\mathbf{X}_t^{k},\qquad \hat{g}_t^{k}=\frac{g_t^{k}}{\sum_{k'}g_t^{k'}},\\
g_t^{k}&=\mathrm{Sigmoid}\big(f_k([\mathbf{X}_t^{k};\,t/P])\big),
\end{aligned}
\label{eq:tvf_fuse}
\end{equation}
where $f_k$ is an MLP, and $k'$ runs over the three representations.

\subsection{Adaptive Prediction Head}
\label{subsec:aph}

\begin{figure}[!t]
\centering
\includegraphics[width=\linewidth]{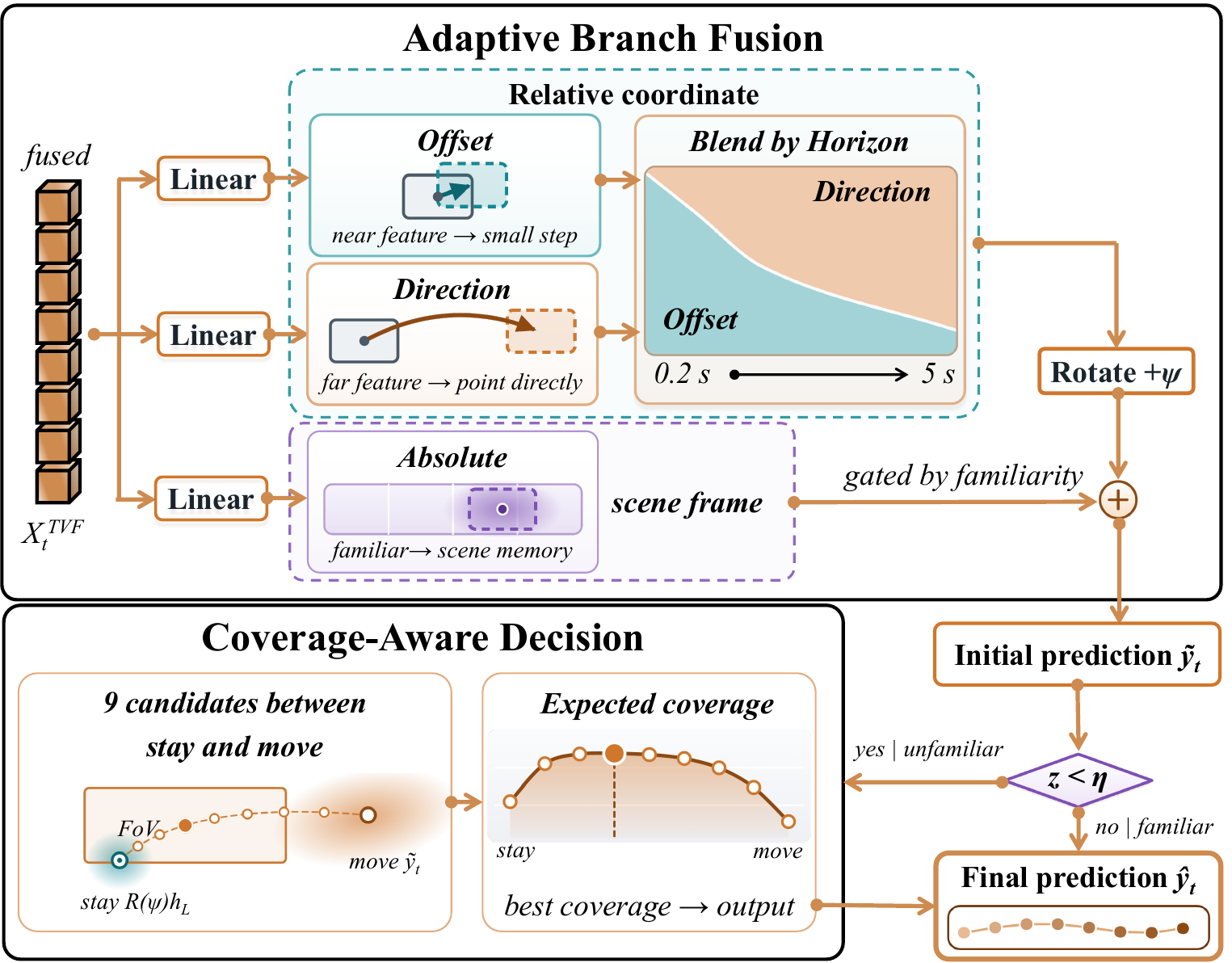}
\caption{Structure of APH.}
\label{fig:aph}
\end{figure}

A single mapping from $\mathbf{X}_t^{\mathrm{TVF}}$ to the viewport direction can hardly serve all prediction horizons and both seen and unseen scenes. Therefore, APH (as shown in Fig.~\ref{fig:aph}) first fuses three branch predictions into an initial prediction and then refines it in unseen scenes by a coverage-aware decision.

\subsubsection{Adaptive Branch Fusion}
In the short term, the viewport stays near $\mathbf{h}_L$, so the offset branch only learns the relative change. It predicts a two-dimensional displacement on the tangent plane at $\mathbf{h}_L$, which the exponential map takes to the sphere. In the long term, the viewport moves far from $\mathbf{h}_L$, and a small deviation in the displacement direction causes a large angular error. The direction branch thus regresses the direction on the sphere directly. Both branches work in viewer-centric coordinates without absolute scene positions. To exploit these positions in seen scenes, the absolute branch regresses the direction in scene coordinates. The three predictions are
\begin{equation}
\begin{aligned}
&\mathbf{y}_t^{\mathrm{off}}=\mathrm{Exp}_{\mathbf{h}_L}\big(\mathbf{W}_{\mathrm{off}}\mathbf{X}_t^{\mathrm{TVF}}\big),\\
&\mathbf{y}_t^{\mathrm{dir}}=\Pi\big(\mathbf{W}_{\mathrm{dir}}\mathbf{X}_t^{\mathrm{TVF}}\big),\quad \mathbf{y}_t^{\mathrm{abs}}=\Pi\big(\mathbf{W}_{\mathrm{abs}}\mathbf{X}_t^{\mathrm{TVF}}\big),
\end{aligned}
\label{eq:aph_branch}
\end{equation}
where $\mathrm{Exp}_{\mathbf{h}_L}(\cdot)$ is the exponential map at $\mathbf{h}_L$, $\Pi(\cdot)$ denotes normalization onto the unit sphere, and $\mathbf{W}_{\mathrm{off}}$, $\mathbf{W}_{\mathrm{dir}}$, and $\mathbf{W}_{\mathrm{abs}}$ are learnable projections. The offset and direction predictions are fused into a relative prediction $\bar{\mathbf{y}}_t$. It is rotated back to scene coordinates by $\mathbf{R}(\psi)$ and fused with $\mathbf{y}_t^{\mathrm{abs}}$ as
\begin{equation}
\begin{aligned}
\bar{\mathbf{y}}_t&=\Pi\big(w_t^{\mathrm{off}}\mathbf{y}_t^{\mathrm{off}}+(1-w_t^{\mathrm{off}})\mathbf{y}_t^{\mathrm{dir}}\big),\\
\tilde{\mathbf{y}}_t&=\Pi\big((1-w_t^{\mathrm{abs}})\mathbf{R}(\psi)\bar{\mathbf{y}}_t+w_t^{\mathrm{abs}}\mathbf{y}_t^{\mathrm{abs}}\big).
\end{aligned}
\label{eq:aph_fuse}
\end{equation}
The weight $w_t^{\mathrm{off}}$ is the Sigmoid of a linear mapping of $\mathbf{X}_t^{\mathrm{TVF}}$ plus a learnable bias per future time step. It shifts the prediction from the offset to the direction branch as the horizon extends. The weight $w_t^{\mathrm{abs}}$ also includes a linear term of $z$, which weights the absolute prediction by content familiarity.

\subsubsection{Coverage-Aware Decision}
In unseen scenes, where $z$ falls below the threshold $\eta$, the ground-truth head orientation deviates more from $\tilde{\mathbf{y}}_t$. The direction with the maximum expected viewport overlap is then usually not $\tilde{\mathbf{y}}_t$ itself~\cite{nowozin2014optimal}. Following the two-state form of the motion prior, the distribution of the ground-truth orientation is modeled as
\begin{equation}
q_t(\boldsymbol{\omega})=\pi_t f_{\mathrm{St}}\big(\mathbf{d}_{\boldsymbol{\omega}};\mathbf{0},\varepsilon_t^{\mathrm{s}}\big)+(1-\pi_t)f_{\mathrm{St}}\big(\mathbf{d}_{\boldsymbol{\omega}};\mathbf{d}_{\tilde{\mathbf{y}}_t},\varepsilon_t^{\mathrm{m}}\big),
\label{eq:aph_dist}
\end{equation}
where $f_{\mathrm{St}}(\mathbf{d};\cdot,\cdot)$ is the two-dimensional Student-t density with the given center and scale, and $\mathbf{d}_{\tilde{\mathbf{y}}_t}$ is the coordinate of $\tilde{\mathbf{y}}_t$ on the tangent plane. The two terms are the staying and moving states, centered at $\mathbf{R}(\psi)\mathbf{h}_L$ and $\tilde{\mathbf{y}}_t$. The stay probability $\pi_t$ depends on the head angular velocity, and the scales $\varepsilon_t^{\mathrm{s}}$ and $\varepsilon_t^{\mathrm{m}}$ grow with the horizon. As a viewport covers a certain range, a direction between $\mathbf{R}(\psi)\mathbf{h}_L$ and $\tilde{\mathbf{y}}_t$ can cover both states. The candidate set $\mathcal{C}_t$ thus contains nine equally spaced directions on the great-circle arc between them. The final prediction is the candidate with the maximum expected viewport overlap~\cite{ahmed2015optimizing},
\begin{equation}
\hat{\mathbf{y}}_t=\arg\max_{\mathbf{c}\in\mathcal{C}_t}\ \mathbb{E}_{\boldsymbol{\omega}\sim q_t}\big[\mathrm{IoU}\big(\mathcal{T}(\mathbf{c}),\mathcal{T}(\boldsymbol{\omega})\big)\big],
\label{eq:aph_decision}
\end{equation}
where $\mathcal{T}(\cdot)$ is the set of tiles covered by the viewport centered at a given direction. The final prediction thus stays close to $\tilde{\mathbf{y}}_t$ at small deviations and shrinks toward $\mathbf{R}(\psi)\mathbf{h}_L$ otherwise. In seen scenes, $\tilde{\mathbf{y}}_t$ is directly taken as the final prediction.

\subsection{Training Strategy and Loss Function}
\label{subsec:training}

\subsubsection{Training Augmentation}
All training videos are seen scenes, so the model never observes low familiarity or invalid scene position information. Therefore, a training augmentation converts each sample with probability $p_{\mathrm{aug}}$ into a simulated unseen sample with both properties. The familiarity is lowered by excluding its video from the memory bank. The scene position information is invalidated by rotating the trajectories, saliency maps, and prediction targets by the same random angle around the vertical axis. This rotation leaves the viewer-centric inputs unchanged, so only the memorized scene positions become invalid. The model thus observes this information as valid at high $z$ and invalid at low $z$, and learns to adjust its reliance accordingly. Moreover, the strength of behavioral patterns varies across datasets, so the displacements of these samples from $\mathbf{h}_L$ are scaled by a random factor.

\subsubsection{Loss Function}
The initial prediction $\tilde{\mathbf{y}}_t$ is supervised by the base loss $\mathcal{L}_{\mathrm{base}}$ of BAT-VP~\cite{chen2026batvp}. To further constrain the viewport overlap, a differentiable tile-level IoU loss is added. Let $\chi_j(\mathbf{y})$ denote the soft membership of the $j$-th tile in the viewport centered at $\mathbf{y}$. It is obtained from their longitude and latitude differences through the Sigmoid function. The loss is
\begin{equation}
\mathcal{L}_{\mathrm{ovl}}=1-\frac{1}{P}\sum_{t=1}^{P}\frac{I_t}{\sum_{j}\big(\chi_j(\tilde{\mathbf{y}}_t)+\chi_j(\mathbf{y}_t)\big)-I_t},
\label{eq:loss_ovl}
\end{equation}
where $I_t=\sum_{j}\chi_j(\tilde{\mathbf{y}}_t)\chi_j(\mathbf{y}_t)$ is the soft intersection of the two viewports. Moreover, eye movements lead head movements. Therefore, the gaze direction $\hat{\mathbf{e}}_{L+t}$ at the \mbox{$t$-th} future time step is also predicted from $\mathbf{X}_t^{\mathrm{TVF}}$, which thus encodes the upcoming head movement. The auxiliary eye loss is
\begin{equation}
\mathcal{L}_{\mathrm{eye}}=\frac{1}{P}\sum_{t=1}^{P}\angle(\hat{\mathbf{e}}_{L+t},\mathbf{e}_{L+t}),
\label{eq:loss_eye}
\end{equation}
where $\mathbf{e}_{L+t}$ is the ground-truth gaze direction. With the loss weights $\lambda_{\mathrm{ovl}}$ and $\lambda_{\mathrm{eye}}$, the total loss is
\begin{equation}
\mathcal{L}=\mathcal{L}_{\mathrm{base}}+\lambda_{\mathrm{ovl}}\mathcal{L}_{\mathrm{ovl}}+\lambda_{\mathrm{eye}}\mathcal{L}_{\mathrm{eye}}.
\label{eq:loss_total}
\end{equation}

\section{Experiments}
\label{sec:experiments}

\subsection{Experimental Setup}
\label{subsec:setup}

\begin{table}[!t]
\centering
\caption{Statistics of the Three Datasets.}
\label{tab:datasets}
\renewcommand{\arraystretch}{1.0}
\setlength{\tabcolsep}{4pt}
\begin{tabular}{@{}lrrrrr@{}}
\toprule
 & & & & \multicolumn{2}{c}{Test samples} \\
\cmidrule(l){5-6}
Dataset & Videos & Viewing records & Training samples & Seen & Unseen \\
\midrule
MMSys18 & 19 & 882 & 8,643 & 1,859 & 3,116 \\
DSAV360 & 85 & 3,167 & 37,628 & 6,368 & 14,509 \\
MM22 & 27 & 2,163 & 76,041 & 17,617 & 25,714 \\
\bottomrule
\end{tabular}
\end{table}

\subsubsection{Datasets and Evaluation Protocols}
Experiments are conducted on three public head--eye datasets, MMSys18~\cite{david2018dataset}, DSAV360~\cite{bernal2023dsav360}, and MM22~\cite{jin2022where}, summarized in Table~\ref{tab:datasets}. As evaluation on seen videos alone cannot reflect generalization, three protocols with different data splits are set up. The seen-video protocol follows BAT-VP~\cite{chen2026batvp} and divides the viewing records of each video by user into training, validation, and test sets. The test videos have thus appeared in training through the records of other users. The unseen-video protocol splits the data by video with four-fold cross-validation, so every video is evaluated once as an unseen video. Since a user has similar head-movement habits across videos, the test users are also excluded from training and validation. The cross-dataset protocol evaluates a model trained on one dataset on the other two without fine-tuning. The video content, user population, and acquisition conditions then change simultaneously.

\subsubsection{Compared Methods}
AdaBAT is compared with seven long-term viewport prediction methods. CVPR18-Imp.~\cite{rondon2022track,xu2018gaze}, TRACK~\cite{rondon2022track}, and \mbox{STAR-VP}~\cite{gao2024starvp} fuse historical trajectories with visual saliency, and MFTR~\cite{zhang2023tile} additionally exploits eye movements with a multimodal fusion Transformer. As most of them degrade markedly on unseen videos, \mbox{EMD-ML}~\cite{zhou2025multiscale} and SPath~\cite{li2026scanpath}, which remain stable, are further selected as strong baselines. BAT-VP~\cite{chen2026batvp} is included to examine the effect of the extensions. All methods are implemented in a unified evaluation framework~\cite{rondon2020unified} with the same data splits, sampling rate, and evaluation metrics. Their hyperparameters are tuned for the best performance, and SPath results are averaged over its twenty generated trajectories.

\subsubsection{Evaluation Metrics}
Prediction accuracy is evaluated by the orthodromic distance (OD) and the tile-level IoU. OD is the angular error between $\hat{\mathbf{y}}_t$ and $\mathbf{y}_t$. IoU measures the overlap between the two viewports. They are defined as
\begin{equation}
\begin{aligned}
\mathrm{OD}_t&=\arccos\big(\mathrm{clip}(\hat{\mathbf{y}}_t^{\top}\mathbf{y}_t,-1,1)\big),\\
\mathrm{IoU}_t&=\frac{|\mathcal{T}(\hat{\mathbf{y}}_t)\cap\mathcal{T}(\mathbf{y}_t)|}{|\mathcal{T}(\hat{\mathbf{y}}_t)\cup\mathcal{T}(\mathbf{y}_t)|},
\end{aligned}
\label{eq:metrics}
\end{equation}
where $\mathrm{clip}(\cdot,-1,1)$ limits its argument to $[-1,1]$, and $|\cdot|$ is the number of tiles in a set. Each metric is reported as the short-term and long-term averages over 0~s to 2~s and 2~s to 5~s, marked by the suffixes S and L. All results are reported as the mean and standard deviation over five random seeds.

\begin{table}[!t]
\centering
\caption{Hyperparameter Settings.}
\label{tab:hyperparams}
\renewcommand{\arraystretch}{1.0}
\setlength{\tabcolsep}{2pt}
\begin{tabular}{@{}lc@{\hspace{6pt}}lc@{}}
\toprule
Hyperparameter & Value & Hyperparameter & Value \\
\cmidrule(r){1-2}\cmidrule(l){3-4}
Sampling rate & 5~Hz & Neighbors per node $K$ & 4 \\
History length $L$ & 30 (6~s) & Candidate directions & 9 \\
Prediction length $P$ & 25 (5~s) & Augmentation prob.\ $p_{\mathrm{aug}}$ & 0.5 \\
Field of view & 100\textdegree{} & Displacement scaling & 0.5 to 2 \\
Tile grid & $9\times16$ & Loss weight $\lambda_{\mathrm{ovl}}$ & 2 \\
Feature dimension $D$ & 256 & Loss weight $\lambda_{\mathrm{eye}}$ & 0.5 \\
Encoder layers & 2 & Optimizer & AdamW \\
Decoder layers & 2 & Learning rate & $1\times10^{-4}$ \\
Attention heads & 8 & Weight decay & 0.05 \\
Dropout rate & 0.25 & Batch size & 32 \\
Fingerprint dimension & 16 & Epochs (MMSys18) & 60 \\
Threshold $\eta$ & 1st percentile & Epochs (DSAV360/MM22) & 20 \\
\bottomrule
\end{tabular}
\end{table}

\subsubsection{Implementation Details}
The hyperparameters are summarized in Table~\ref{tab:hyperparams}, where the threshold $\eta$ is the 1st percentile of $z$ on the validation set. The visual features are extracted by a frozen ResNet-50~\cite{he2016deep} pretrained on ImageNet~\cite{deng2009imagenet}. The saliency maps are generated offline by the official implementation of PAVER~\cite{yun2022panoramic}. The three datasets share the same settings, except for the training epochs. All experiments run in PyTorch on a single NVIDIA RTX PRO 6000 GPU.

\begin{figure*}[!t]
\centering
\includegraphics[width=\textwidth]{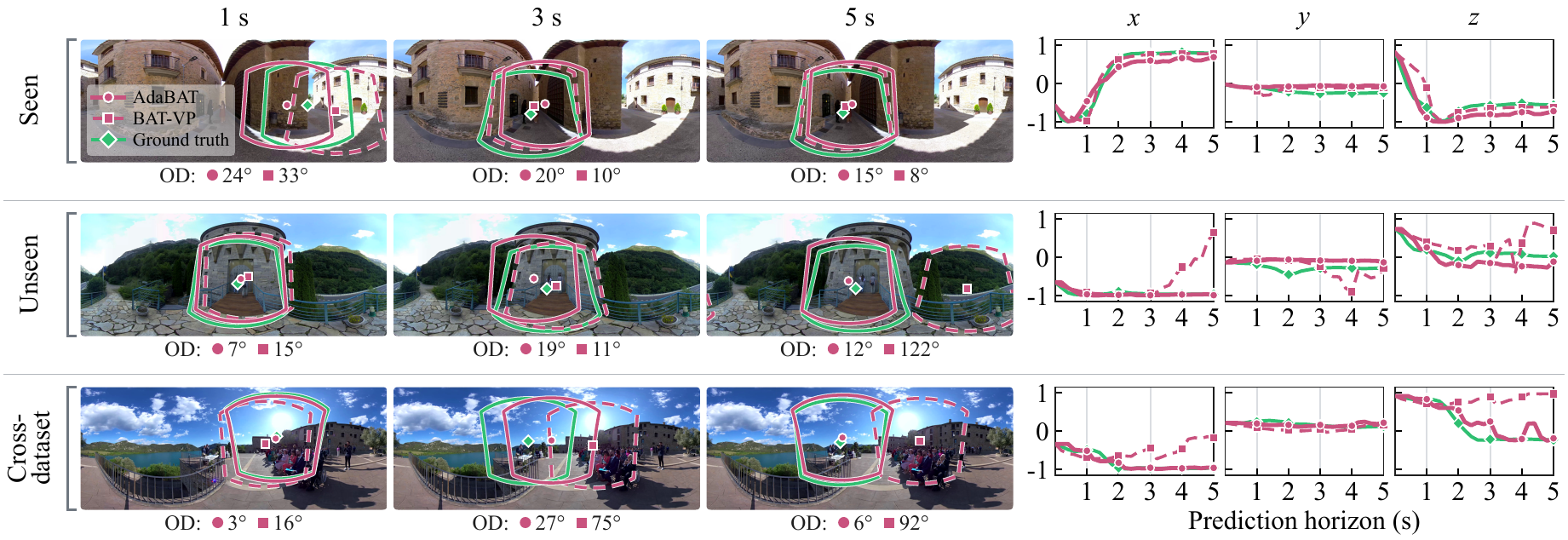}
\caption{Predictions of AdaBAT and BAT-VP on a representative sequence under each evaluation protocol.}
\label{fig:vis}
\end{figure*}

\subsection{Visualization Analysis}
\label{subsec:visualization}
To illustrate the predictions of AdaBAT, Fig.~\ref{fig:vis} compares it with BAT-VP~\cite{chen2026batvp} on a representative sequence under each protocol. On the left, the predicted and ground-truth viewports at 1~s, 3~s, and 5~s are overlaid on the frames with their OD annotated. On the right, the three coordinate components of the predicted direction are plotted over the horizon.

On seen videos, the OD of both methods stays below half of the field of view, and their curves closely follow the ground truth. On unseen videos, BAT-VP still tracks the ground truth within 3~s. However, its OD at 5~s rises to 122\textdegree{}, and its predicted viewport no longer overlaps the ground truth. By contrast, the OD of AdaBAT at 5~s is only 12\textdegree{}, and its viewport almost coincides with the ground truth. Under the cross-dataset protocol, BAT-VP already deviates markedly at 3~s, whereas the OD of AdaBAT never exceeds 27\textdegree{} and is only 6\textdegree{} at 5~s.

This stability comes from viewer-centric coordinates, which keep AdaBAT from memorizing absolute scene positions. As this information still benefits seen videos, CFE gates it by content familiarity, so AdaBAT stays accurate on seen videos.

\begin{table*}[!t]
\centering
\caption{Comparison With Existing Methods on Seen and Unseen Videos.}
\label{tab:seen_unseen}
\renewcommand{\arraystretch}{1.0}
\setlength{\tabcolsep}{2pt}
\begin{adjustbox}{max width=\textwidth}
\begin{tabular}{@{}lc*{4}{c}>{\hspace{6pt}}c*{3}{c}>{\hspace{6pt}}c*{3}{c}@{}}
\toprule
& & \multicolumn{4}{c}{MMSys18} & \multicolumn{4}{c}{DSAV360} & \multicolumn{4}{c}{MM22} \\
\cmidrule(lr){3-6}\cmidrule(lr){7-10}\cmidrule(lr){11-14}
Method & Publication & IoU-S$\uparrow$ & IoU-L$\uparrow$ & OD-S$\downarrow$ & OD-L$\downarrow$ & IoU-S$\uparrow$ & IoU-L$\uparrow$ & OD-S$\downarrow$ & OD-L$\downarrow$ & IoU-S$\uparrow$ & IoU-L$\uparrow$ & OD-S$\downarrow$ & OD-L$\downarrow$ \\
\midrule
\multicolumn{14}{c}{\textit{Seen videos}} \\
\midrule
CVPR18-Imp.\cite{xu2018gaze} & CVPR'18 & 56.07\pmstd{0.36} & 30.25\pmstd{0.42} & 29.01\pmstd{0.28} & 61.70\pmstd{0.37} & 63.83\pmstd{0.19} & 38.95\pmstd{0.17} & 24.48\pmstd{0.16} & 53.55\pmstd{0.21} & 73.75\pmstd{0.36} & 60.08\pmstd{0.07} & 16.42\pmstd{0.17} & 29.96\pmstd{0.09} \\
TRACK\cite{rondon2022track} & TPAMI'22 & 59.20\pmstd{0.51} & 31.37\pmstd{0.58} & 27.50\pmstd{0.23} & 61.31\pmstd{0.51} & 66.45\pmstd{0.15} & 40.03\pmstd{0.38} & 22.99\pmstd{0.14} & 52.62\pmstd{0.23} & 75.78\pmstd{0.19} & 61.53\pmstd{0.16} & 15.24\pmstd{0.04} & 28.62\pmstd{0.05} \\
MFTR\cite{zhang2023tile} & MM'23 & 56.67\pmstd{1.47} & 31.49\pmstd{0.28} & 31.39\pmstd{1.35} & 65.91\pmstd{0.87} & 62.08\pmstd{0.38} & 38.54\pmstd{0.34} & 29.40\pmstd{0.31} & 60.51\pmstd{0.63} & 71.76\pmstd{0.27} & 59.36\pmstd{0.17} & 19.62\pmstd{0.22} & 32.73\pmstd{0.09} \\
STAR-VP\cite{gao2024starvp} & MM'24 & 59.01\pmstd{0.27} & 32.29\pmstd{0.33} & \underline{26.24}\pmstd{0.29} & 58.09\pmstd{0.31} & 59.49\pmstd{1.19} & 39.81\pmstd{0.73} & 26.13\pmstd{1.70} & 51.08\pmstd{0.84} & 74.61\pmstd{0.85} & 61.38\pmstd{0.32} & 15.98\pmstd{0.49} & 28.65\pmstd{0.32} \\
EMD-ML\cite{zhou2025multiscale} & TOMM'25 & 58.64\pmstd{0.28} & 29.93\pmstd{0.31} & 27.16\pmstd{0.25} & 60.82\pmstd{0.41} & 66.95\pmstd{0.13} & 36.99\pmstd{0.60} & 22.92\pmstd{0.11} & 53.54\pmstd{0.19} & 76.70\pmstd{0.43} & 60.31\pmstd{0.23} & 15.99\pmstd{0.24} & 29.90\pmstd{0.16} \\
SPath\cite{li2026scanpath} & TPAMI'26 & 55.43\pmstd{0.36} & 24.91\pmstd{0.29} & 31.91\pmstd{0.36} & 70.15\pmstd{0.27} & 66.43\pmstd{0.20} & 33.30\pmstd{0.31} & 23.53\pmstd{0.16} & 60.82\pmstd{0.21} & 75.75\pmstd{0.34} & 55.15\pmstd{0.12} & 16.17\pmstd{0.10} & 34.50\pmstd{0.08} \\
\rowcolor{prevbg}  BAT-VP\cite{chen2026batvp} & MM'26 & \underline{61.05}\pmstd{0.31} & \underline{34.65}\pmstd{0.20} & 26.40\pmstd{0.23} & \textbf{57.72}\pmstd{0.36} & \underline{68.05}\pmstd{0.49} & \underline{44.79}\pmstd{0.53} & \underline{21.86}\pmstd{0.59} & \textbf{48.92}\pmstd{1.01} & \underline{78.04}\pmstd{0.17} & \underline{64.50}\pmstd{0.12} & \underline{13.93}\pmstd{0.07} & \textbf{26.39}\pmstd{0.12} \\
\rowcolor{oursbg}\textbf{AdaBAT} & -- & \textbf{63.68}\pmstd{0.20} & \textbf{34.70}\pmstd{0.23} & \textbf{24.32}\pmstd{0.16} & \underline{57.92}\pmstd{0.43} & \textbf{69.23}\pmstd{0.05} & \textbf{44.82}\pmstd{0.13} & \textbf{21.23}\pmstd{0.04} & \underline{49.20}\pmstd{0.17} & \textbf{78.88}\pmstd{0.03} & \textbf{64.52}\pmstd{0.05} & \textbf{13.65}\pmstd{0.02} & \underline{26.57}\pmstd{0.06} \\
\midrule
\multicolumn{14}{c}{\textit{Unseen videos}} \\
\midrule
CVPR18-Imp.\cite{xu2018gaze} & CVPR'18 & 54.88\pmstd{0.56} & 27.80\pmstd{0.17} & 30.11\pmstd{0.50} & 65.96\pmstd{0.42} & 58.26\pmstd{0.24} & 31.10\pmstd{0.37} & 28.41\pmstd{0.23} & 63.34\pmstd{0.65} & 72.02\pmstd{0.29} & 57.91\pmstd{0.32} & 17.36\pmstd{0.15} & 31.45\pmstd{0.34} \\
TRACK\cite{rondon2022track} & TPAMI'22 & 57.07\pmstd{0.60} & 27.50\pmstd{0.40} & 28.51\pmstd{0.39} & 66.18\pmstd{0.74} & 63.02\pmstd{0.22} & 30.31\pmstd{1.01} & 25.89\pmstd{0.14} & 64.96\pmstd{1.51} & 74.74\pmstd{0.10} & 57.15\pmstd{0.06} & 16.03\pmstd{0.04} & 32.48\pmstd{0.18} \\
MFTR\cite{zhang2023tile} & MM'23 & 54.15\pmstd{0.48} & 30.63\pmstd{0.16} & 33.75\pmstd{0.34} & 68.55\pmstd{0.55} & 60.96\pmstd{0.27} & 35.85\pmstd{0.19} & 29.49\pmstd{0.18} & 63.32\pmstd{0.10} & 72.45\pmstd{0.07} & 60.74\pmstd{0.17} & 18.95\pmstd{0.13} & 31.37\pmstd{0.28} \\
STAR-VP\cite{gao2024starvp} & MM'24 & 59.95\pmstd{0.38} & 30.44\pmstd{0.49} & 26.77\pmstd{0.29} & 64.72\pmstd{0.49} & 59.03\pmstd{1.17} & 29.65\pmstd{0.56} & 28.79\pmstd{0.81} & 68.41\pmstd{1.12} & 74.09\pmstd{0.25} & 57.03\pmstd{0.09} & 16.53\pmstd{0.18} & 32.77\pmstd{0.06} \\
EMD-ML\cite{zhou2025multiscale} & TOMM'25 & 60.82\pmstd{0.27} & 30.33\pmstd{0.23} & \underline{24.92}\pmstd{0.30} & 63.62\pmstd{0.28} & 64.20\pmstd{0.05} & \underline{36.26}\pmstd{0.05} & 24.53\pmstd{0.06} & \underline{58.40}\pmstd{0.07} & 76.86\pmstd{0.23} & 60.69\pmstd{0.18} & 14.97\pmstd{0.11} & 29.75\pmstd{0.12} \\
SPath\cite{li2026scanpath} & TPAMI'26 & 54.75\pmstd{0.30} & 25.41\pmstd{0.15} & 32.14\pmstd{0.38} & 70.38\pmstd{0.30} & \underline{65.51}\pmstd{0.14} & 34.53\pmstd{0.15} & \underline{24.26}\pmstd{0.09} & 59.17\pmstd{0.29} & 76.41\pmstd{0.06} & 58.57\pmstd{0.07} & 15.06\pmstd{0.06} & 31.56\pmstd{0.04} \\
\rowcolor{prevbg}  BAT-VP\cite{chen2026batvp} & MM'26 & \underline{61.68}\pmstd{0.20} & \underline{31.08}\pmstd{0.19} & 25.13\pmstd{0.17} & \underline{63.03}\pmstd{0.36} & 64.10\pmstd{0.04} & 31.83\pmstd{0.42} & 24.96\pmstd{0.05} & 64.34\pmstd{0.57} & \underline{78.68}\pmstd{0.14} & \underline{62.59}\pmstd{0.31} & \underline{14.70}\pmstd{0.07} & \underline{28.31}\pmstd{0.24} \\
\rowcolor{oursbg}\textbf{AdaBAT} & -- & \textbf{65.11}\pmstd{0.14} & \textbf{33.71}\pmstd{0.21} & \textbf{24.10}\pmstd{0.14} & \textbf{61.16}\pmstd{0.29} & \textbf{67.73}\pmstd{0.03} & \textbf{40.65}\pmstd{0.04} & \textbf{23.42}\pmstd{0.03} & \textbf{55.36}\pmstd{0.08} & \textbf{80.11}\pmstd{0.02} & \textbf{64.69}\pmstd{0.01} & \textbf{13.34}\pmstd{0.01} & \textbf{27.85}\pmstd{0.02} \\
\bottomrule
\end{tabular}
\end{adjustbox}
\end{table*}

\subsection{Comparison With Existing Methods}
\label{subsec:comparison}
In Tables~\ref{tab:seen_unseen} and~\ref{tab:cross_long}, the best and second-best results are in bold and underlined, respectively.

\subsubsection{Seen and Unseen Videos}
As shown in Table~\ref{tab:seen_unseen}, AdaBAT achieves the best short-term results on all three datasets under the seen-video protocol. On MMSys18, its \mbox{IoU-S} and \mbox{OD-S} are 63.68 and 24.32\textdegree{}, improving on BAT-VP by 4.3\% and 7.9\%, respectively. In the long term, the two methods differ by at most 0.05 in \mbox{IoU-L} and 0.3\textdegree{} in \mbox{OD-L}.

Under the unseen-video protocol, the compared methods diverge markedly. CVPR18-Imp., TRACK, \mbox{STAR-VP}, and BAT-VP all fuse video content, and their results generally fall below those on seen videos. For instance, the \mbox{IoU-L} of BAT-VP on DSAV360 drops from 44.79 to 31.83. By contrast, \mbox{EMD-ML} and SPath remain stable, but their long-term accuracy on seen videos is markedly lower. Existing methods thus can hardly perform well under both protocols. In comparison, AdaBAT achieves the best results in all metrics on the three datasets. Its \mbox{IoU-S} and \mbox{IoU-L} exceed those of the second-best method by at least 1.81\% and 3.35\%, respectively. On DSAV360, where existing methods degrade the most, its \mbox{IoU-L} reaches 40.65. This exceeds the second-best \mbox{EMD-ML} by 12.1\% and BAT-VP by 27.7\%. Moreover, AdaBAT is more stable across random seeds than the other methods.

These differences originate from how each method uses scene position information. Most methods fusing video content rely on this information, so their accuracy drops on unseen videos, where it is no longer valid. \mbox{EMD-ML} and SPath avoid this reliance at the cost of the panoramic content and are thus less accurate on seen videos. By contrast, APH lets this information take effect only in familiar scenes, preserving the long-term accuracy of AdaBAT on seen videos. In unseen scenes, long-term prediction is instead guided by the panoramic content that \mbox{EMD-ML} and SPath discard. This guidance remains effective, as PGE and PI-BMVA are scene-independent. In addition, APH improves short-term accuracy by predicting the displacement from the current head orientation.

\begin{table*}[!t]
\centering
\caption{Cross-Dataset Comparison on the Long-Term Metrics.}
\label{tab:cross_long}
\renewcommand{\arraystretch}{1.0}
\setlength{\tabcolsep}{2.5pt}
\begin{adjustbox}{max width=\textwidth}
\begin{tabular}{@{}l*{12}{c}@{}}
\toprule
 & \multicolumn{4}{c}{MMSys18 $\rightarrow$} & \multicolumn{4}{c}{DSAV360 $\rightarrow$} & \multicolumn{4}{c}{MM22 $\rightarrow$} \\
\cmidrule(lr){2-5}\cmidrule(lr){6-9}\cmidrule(lr){10-13}
 & \multicolumn{2}{c}{DSAV360} & \multicolumn{2}{c}{MM22} & \multicolumn{2}{c}{MMSys18} & \multicolumn{2}{c}{MM22} & \multicolumn{2}{c}{MMSys18} & \multicolumn{2}{c}{DSAV360} \\
\cmidrule(lr){2-3}\cmidrule(lr){4-5}\cmidrule(lr){6-7}\cmidrule(lr){8-9}\cmidrule(lr){10-11}\cmidrule(lr){12-13}
Method & IoU-L$\uparrow$ & OD-L$\downarrow$ & IoU-L$\uparrow$ & OD-L$\downarrow$ & IoU-L$\uparrow$ & OD-L$\downarrow$ & IoU-L$\uparrow$ & OD-L$\downarrow$ & IoU-L$\uparrow$ & OD-L$\downarrow$ & IoU-L$\uparrow$ & OD-L$\downarrow$ \\
\midrule
CVPR18-Imp.\cite{xu2018gaze} & 29.49\pmstd{0.43} & 66.19\pmstd{0.53} & 46.88\pmstd{1.02} & 42.39\pmstd{0.97} & 23.97\pmstd{0.49} & 72.32\pmstd{0.55} & 43.81\pmstd{1.87} & 45.26\pmstd{1.83} & 26.95\pmstd{0.23} & 71.22\pmstd{0.54} & 35.05\pmstd{0.13} & 62.55\pmstd{0.06} \\
TRACK\cite{rondon2022track}	 & 26.44\pmstd{0.53} & 69.99\pmstd{0.70} & 42.56\pmstd{0.44} & 45.75\pmstd{1.03} & 20.45\pmstd{0.91} & 79.24\pmstd{2.61} & 38.72\pmstd{1.63} & 51.34\pmstd{1.80} & 26.04\pmstd{0.37} & 71.96\pmstd{0.80} & 33.62\pmstd{0.49} & 63.67\pmstd{0.72} \\
MFTR\cite{zhang2023tile} & 32.51\pmstd{0.77} & 67.99\pmstd{1.09} & 47.15\pmstd{2.15} & 46.12\pmstd{3.46} & 27.62\pmstd{0.11} & 71.80\pmstd{0.29} & 52.47\pmstd{0.90} & 40.02\pmstd{0.53} & 26.92\pmstd{0.60} & 71.81\pmstd{0.45} & 35.76\pmstd{0.35} & 64.42\pmstd{0.97} \\
STAR-VP\cite{gao2024starvp} & 29.18\pmstd{1.35} & 68.80\pmstd{2.16} & 44.89\pmstd{2.01} & 45.95\pmstd{2.37} & 27.59\pmstd{1.64} & 69.30\pmstd{3.20} & 46.95\pmstd{4.42} & 43.37\pmstd{5.24} & 26.81\pmstd{0.65} & 71.30\pmstd{0.95} & 32.55\pmstd{0.44} & 66.20\pmstd{0.78} \\
EMD-ML\cite{zhou2025multiscale}	 & 32.67\pmstd{0.70} & 62.02\pmstd{0.76} & \underline{51.28}\pmstd{0.74} & \underline{38.87}\pmstd{0.85} & 28.42\pmstd{0.55} & 66.73\pmstd{0.29} & \underline{55.48}\pmstd{1.42} & \underline{35.70}\pmstd{0.73} & 26.90\pmstd{0.28} & \underline{70.90}\pmstd{0.42} & \underline{36.03}\pmstd{0.18} & 61.82\pmstd{0.33} \\
SPath\cite{li2026scanpath} & \underline{33.34}\pmstd{0.56} & \underline{61.01}\pmstd{0.29} & 50.28\pmstd{1.09} & 39.02\pmstd{0.89} & 25.31\pmstd{0.19} & 69.08\pmstd{0.79} & 47.93\pmstd{1.37} & 40.68\pmstd{0.98} & 25.69\pmstd{0.42} & 72.13\pmstd{0.78} & 35.30\pmstd{0.26} & \underline{60.76}\pmstd{0.43} \\
\rowcolor{prevbg} BAT-VP\cite{chen2026batvp} & 31.47\pmstd{0.24} & 65.41\pmstd{0.50} & 48.96\pmstd{1.05} & 41.71\pmstd{1.08} & \underline{28.75}\pmstd{0.94} & \underline{66.32}\pmstd{1.50} & 45.57\pmstd{2.01} & 44.35\pmstd{2.42} & \underline{27.02}\pmstd{0.14} & 71.08\pmstd{0.31} & 35.89\pmstd{0.04} & 62.19\pmstd{0.21} \\
\rowcolor{oursbg}\textbf{AdaBAT} & \textbf{38.32}\pmstd{0.10} & \textbf{58.65}\pmstd{0.15} & \textbf{55.10}\pmstd{0.73} & \textbf{38.13}\pmstd{0.82} & \textbf{29.55}\pmstd{0.18} & \textbf{66.24}\pmstd{0.30} & \textbf{58.34}\pmstd{0.25} & \textbf{34.78}\pmstd{0.37} & \textbf{27.37}\pmstd{0.11} & \textbf{70.51}\pmstd{0.17} & \textbf{38.58}\pmstd{0.09} & \textbf{59.13}\pmstd{0.08} \\
\bottomrule
\end{tabular}
\end{adjustbox}
\end{table*}

\begin{figure}[!t]
\centering
\includegraphics[width=0.804\linewidth]{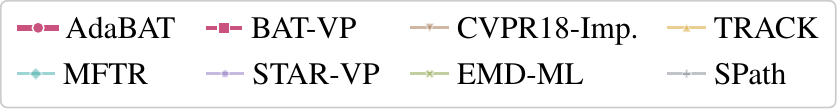}\\[1pt]
\includegraphics[width=0.49\linewidth]{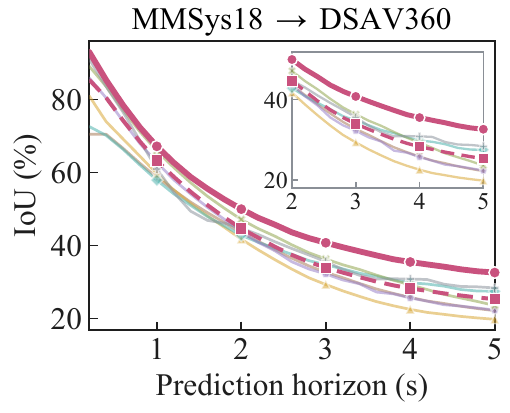}\hfil
\includegraphics[width=0.49\linewidth]{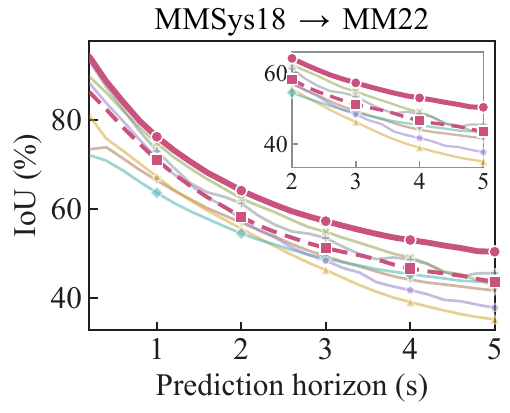}\\[1pt]
\includegraphics[width=0.49\linewidth]{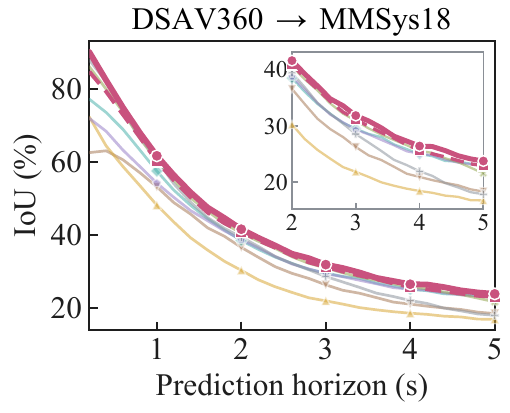}\hfil
\includegraphics[width=0.49\linewidth]{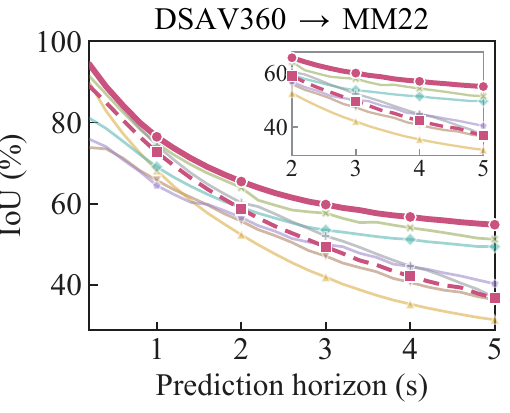}\\[1pt]
\includegraphics[width=0.49\linewidth]{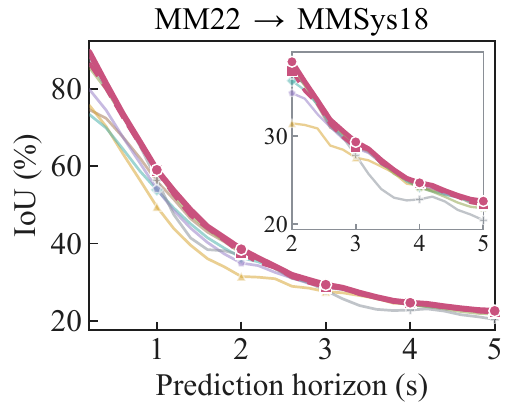}\hfil
\includegraphics[width=0.49\linewidth]{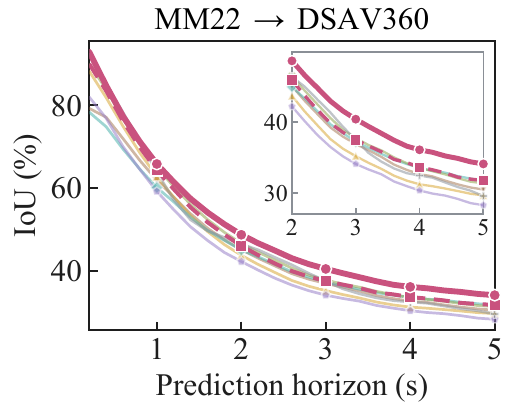}
\caption{IoU at each prediction horizon under the cross-dataset protocol.}
\label{fig:cross_horizon}
\end{figure}

\subsubsection{Cross-Dataset Generalization}
Under the more demanding cross-dataset protocol, AdaBAT achieves the best \mbox{IoU-L} and \mbox{OD-L} in all six transfer settings, as shown in Table~\ref{tab:cross_long}. From MMSys18 to DSAV360, its \mbox{IoU-L} and \mbox{OD-L} improve on the second-best SPath by 14.9\% and 3.9\%, respectively. From DSAV360 to MM22, they are 58.34 and 34.78\textdegree{}, improving on BAT-VP by 28.0\% and 21.6\%. Its standard deviation averaged over the six settings is only 0.28, whereas those of existing methods range from 0.60 to 2.10. The second-best results are mostly achieved by \mbox{EMD-ML} and SPath, which do not rely on panoramic content. Thus, the methods that directly fuse video content can hardly benefit from it across datasets.

Fig.~\ref{fig:cross_horizon} further plots the IoU at each prediction horizon. AdaBAT keeps the highest IoU over almost the entire horizon, and its margin gradually widens with DSAV360 and MM22 as the target datasets. From DSAV360 to MM22, its IoU at 5~s remains 54.84, whereas that of BAT-VP drops to 36.76. Thus, the accuracy of AdaBAT decays much more slowly.

Besides video content, user behavior such as motion amplitude also varies across datasets. Therefore, neither the content reliance nor the motion patterns learned from a single dataset transfer directly. By contrast, the content cues of AdaBAT are scene-independent. The expected displacement of its motion prior is proportional to the head angular velocity, and the training augmentation randomly scales the displacements. AdaBAT is thus more robust to the distribution shift. The slower long-term decay is attributed to the coverage-aware decision. It shrinks the final prediction toward the current head orientation at large deviations, which suppresses error accumulation.

\subsubsection{Computational Overhead}
To assess deployment feasibility, all methods are measured in the same environment. In Table~\ref{tab:overhead}, Mem is the peak GPU memory and $B$ is the batch size. AdaBAT has 5.76~M parameters, 7.7\% fewer than BAT-VP. This reduction comes from PGE, whose node attributes are five behavioral features rather than 2048-dimensional visual features. The inference latency of AdaBAT, including familiarity estimation and the coverage-aware decision, is 10.23~ms on GPU and 10.67~ms on CPU. It is less than 2~ms higher than that of BAT-VP and only about one twentieth of the 200~ms sampling interval. A prediction can thus be completed at every sampling instant, whereas the latency of TRACK and SPath exceeds this interval. As SPath relies on a CUDA extension, its results with a batch size of 32 and on CPU are not reported. Although \mbox{EMD-ML} is the lightest and fastest method, its \mbox{IoU-L} is lower than that of AdaBAT under all three protocols.

\begin{table}[!t]
\centering
\caption{Overhead Comparison.}
\label{tab:overhead}
\renewcommand{\arraystretch}{1.0}
\setlength{\tabcolsep}{3pt}
\begin{tabular}{@{}lccccc@{}}
\toprule
 & & \multicolumn{2}{c}{Mem (MB)} & GPU (ms) & CPU (ms) \\
\cmidrule(lr){3-4}
Method & Params (M) & $B=1$ & $B=32$ & $B=1$ & $B=1$ \\
\midrule
CVPR18-Imp.\cite{xu2018gaze} & 22.95 & 119.7 & 618.9 & 63.59 & 140.10 \\
TRACK\cite{rondon2022track} & 172.57 & 1469.4 & 2046.7 & 226.46 & 481.20 \\
MFTR\cite{zhang2023tile} & 13.81 & 178.3 & 2386.4 & 55.63 & 72.18 \\
STAR-VP\cite{gao2024starvp} & 12.30 & 185.8 & 3268.2 & 8.49 & 53.05 \\
EMD-ML\cite{zhou2025multiscale} & 3.10 & 37.3 & 53.3 & 4.47 & 8.35 \\
SPath\cite{li2026scanpath} & 25.20 & 4519.0 & -- & 1193.91 & -- \\
\rowcolor{prevbg} BAT-VP\cite{chen2026batvp} & 6.24 & 41.1 & 74.3 & 9.10 & 9.15 \\
\rowcolor{oursbg}\textbf{AdaBAT} & 5.76 & 40.0 & 87.8 & 10.23 & 10.67 \\
\bottomrule
\end{tabular}
\end{table}

\begin{table*}[!t]
\centering
\caption{Ablation Study. Cross-Dataset Results Are Averaged Over the Two Source Datasets.}
\label{tab:ablation_merged}
\renewcommand{\arraystretch}{1.0}
\setlength{\tabcolsep}{2.5pt}
\begin{adjustbox}{max width=\textwidth}
\begin{tabular}{@{}l*{4}{c}>{\hspace{5pt}}c*{3}{c}>{\hspace{5pt}}c*{3}{c}@{}}
\toprule
 & \multicolumn{4}{c}{Seen videos} & \multicolumn{4}{c}{Unseen videos} & \multicolumn{4}{c}{Cross-dataset} \\
\cmidrule(lr){2-5}\cmidrule(lr){6-9}\cmidrule(lr){10-13}
Variant & IoU-S$\uparrow$ & IoU-L$\uparrow$ & OD-S$\downarrow$ & OD-L$\downarrow$ & IoU-S$\uparrow$ & IoU-L$\uparrow$ & OD-S$\downarrow$ & OD-L$\downarrow$ & IoU-S$\uparrow$ & IoU-L$\uparrow$ & OD-S$\downarrow$ & OD-L$\downarrow$ \\
\midrule
\multicolumn{13}{c}{\textit{MMSys18}} \\
\midrule
w/o CFE & 63.34\pmstd{0.05} & 33.52\pmstd{0.14} & 24.66\pmstd{0.10} & 59.88\pmstd{0.26} & 65.08\pmstd{0.10} & 33.07\pmstd{0.30} & 24.19\pmstd{0.09} & 61.77\pmstd{0.59} & 60.53\pmstd{0.10} & 28.28\pmstd{0.06} & 28.16\pmstd{0.05} & 68.69\pmstd{0.06} \\
w/o APH & 63.04\pmstd{0.16} & 33.83\pmstd{0.37} & 24.45\pmstd{0.09} & 59.40\pmstd{0.35} & 63.54\pmstd{0.26} & 31.59\pmstd{0.50} & 24.83\pmstd{0.20} & 62.32\pmstd{0.38} & 60.56\pmstd{0.11} & 27.70\pmstd{0.40} & 28.07\pmstd{0.08} & 68.67\pmstd{0.48} \\
w/o SAM & 62.71\pmstd{0.22} & 34.26\pmstd{0.16} & 25.23\pmstd{0.19} & 59.49\pmstd{0.12} & 64.72\pmstd{0.22} & 33.39\pmstd{0.05} & 24.56\pmstd{0.15} & 62.00\pmstd{0.22} & 60.14\pmstd{0.03} & 28.23\pmstd{0.09} & 28.50\pmstd{0.04} & 69.05\pmstd{0.13} \\
w/o PGE & 63.33\pmstd{0.10} & 34.10\pmstd{0.02} & 24.64\pmstd{0.08} & 58.84\pmstd{0.10} & 65.05\pmstd{0.23} & 32.98\pmstd{0.41} & 24.18\pmstd{0.19} & 61.60\pmstd{0.58} & 60.63\pmstd{0.10} & 28.02\pmstd{0.05} & 28.11\pmstd{0.11} & 68.69\pmstd{0.12} \\
w/o PI-BMVA & 62.60\pmstd{0.24} & 31.46\pmstd{0.08} & 25.01\pmstd{0.29} & 61.84\pmstd{0.08} & 64.97\pmstd{0.08} & 33.21\pmstd{0.15} & 24.17\pmstd{0.03} & 61.48\pmstd{0.17} & 60.43\pmstd{0.05} & 27.68\pmstd{0.08} & 28.19\pmstd{0.04} & 69.32\pmstd{0.04} \\
w/o training aug & 63.26\pmstd{0.42} & 34.26\pmstd{0.25} & 24.57\pmstd{0.35} & 59.19\pmstd{0.62} & 65.09\pmstd{0.09} & 33.13\pmstd{0.34} & 24.14\pmstd{0.07} & 61.59\pmstd{0.53} & 60.21\pmstd{0.11} & 28.13\pmstd{0.17} & 28.75\pmstd{0.11} & 68.86\pmstd{0.22} \\
\rowcolor{oursbg}\textbf{AdaBAT} & \textbf{63.68}\pmstd{0.20} & \textbf{34.70}\pmstd{0.23} & \textbf{24.32}\pmstd{0.16} & \textbf{57.92}\pmstd{0.43} & \textbf{65.11}\pmstd{0.14} & \textbf{33.71}\pmstd{0.21} & \textbf{24.10}\pmstd{0.14} & \textbf{61.16}\pmstd{0.29} & \textbf{60.72}\pmstd{0.11} & \textbf{28.46}\pmstd{0.15} & \textbf{28.03}\pmstd{0.11} & \textbf{68.38}\pmstd{0.23} \\
\midrule
\multicolumn{13}{c}{\textit{DSAV360}} \\
\midrule
w/o CFE & 68.85\pmstd{0.02} & 43.24\pmstd{0.03} & 21.54\pmstd{0.02} & 50.86\pmstd{0.18} & 67.63\pmstd{0.01} & 40.53\pmstd{0.03} & 23.50\pmstd{0.01} & 55.45\pmstd{0.07} & 66.98\pmstd{0.02} & 38.13\pmstd{0.12} & 24.25\pmstd{0.04} & 58.93\pmstd{0.14} \\
w/o APH & 68.91\pmstd{0.07} & 44.05\pmstd{0.15} & 21.29\pmstd{0.05} & 49.26\pmstd{0.30} & 66.52\pmstd{0.13} & 37.34\pmstd{0.39} & 23.89\pmstd{0.09} & 57.30\pmstd{0.60} & 66.13\pmstd{0.09} & 36.57\pmstd{0.24} & 24.82\pmstd{0.05} & 59.68\pmstd{0.33} \\
w/o SAM & 68.54\pmstd{0.02} & 44.49\pmstd{0.03} & 21.76\pmstd{0.02} & 50.09\pmstd{0.08} & 67.13\pmstd{0.02} & 40.49\pmstd{0.06} & 23.66\pmstd{0.02} & 55.73\pmstd{0.13} & 66.38\pmstd{0.02} & 38.18\pmstd{0.15} & 24.52\pmstd{0.04} & 59.57\pmstd{0.24} \\
w/o PGE & 69.15\pmstd{0.02} & 44.02\pmstd{0.02} & 21.28\pmstd{0.02} & 49.51\pmstd{0.14} & 67.65\pmstd{0.05} & 40.03\pmstd{0.10} & 23.49\pmstd{0.03} & 55.57\pmstd{0.16} & 66.93\pmstd{0.05} & 37.90\pmstd{0.03} & 24.28\pmstd{0.06} & 59.26\pmstd{0.12} \\
w/o PI-BMVA & 67.98\pmstd{0.09} & 39.73\pmstd{0.20} & 22.20\pmstd{0.07} & 55.26\pmstd{0.18} & 67.34\pmstd{0.06} & 40.21\pmstd{0.04} & 23.51\pmstd{0.07} & 55.55\pmstd{0.03} & 66.82\pmstd{0.20} & 38.05\pmstd{0.05} & 24.33\pmstd{0.13} & 59.10\pmstd{0.18} \\
w/o training aug & 69.12\pmstd{0.04} & 44.55\pmstd{0.13} & 21.33\pmstd{0.02} & 49.53\pmstd{0.20} & 67.50\pmstd{0.02} & 40.30\pmstd{0.06} & 23.56\pmstd{0.02} & 55.88\pmstd{0.11} & 66.72\pmstd{0.04} & 37.27\pmstd{0.07} & 24.52\pmstd{0.04} & 60.76\pmstd{0.04} \\
\rowcolor{oursbg}\textbf{AdaBAT} & \textbf{69.23}\pmstd{0.05} & \textbf{44.82}\pmstd{0.13} & \textbf{21.23}\pmstd{0.04} & \textbf{49.20}\pmstd{0.17} & \textbf{67.73}\pmstd{0.03} & \textbf{40.65}\pmstd{0.04} & \textbf{23.42}\pmstd{0.03} & \textbf{55.36}\pmstd{0.08} & \textbf{67.05}\pmstd{0.05} & \textbf{38.45}\pmstd{0.10} & \textbf{24.24}\pmstd{0.06} & \textbf{58.89}\pmstd{0.12} \\
\midrule
\multicolumn{13}{c}{\textit{MM22}} \\
\midrule
w/o CFE & 78.67\pmstd{0.01} & 63.90\pmstd{0.03} & 13.87\pmstd{0.02} & 27.29\pmstd{0.02} & 80.08\pmstd{0.02} & 64.53\pmstd{0.01} & 13.37\pmstd{0.01} & 27.86\pmstd{0.02} & 76.72\pmstd{0.06} & 56.60\pmstd{0.05} & 15.91\pmstd{0.06} & 36.68\pmstd{0.17} \\
w/o APH & 78.39\pmstd{0.10} & 63.72\pmstd{0.07} & 13.88\pmstd{0.05} & 26.72\pmstd{0.01} & 79.36\pmstd{0.08} & 63.19\pmstd{0.19} & 13.43\pmstd{0.03} & 28.34\pmstd{0.17} & 74.25\pmstd{0.21} & 47.62\pmstd{0.82} & 17.30\pmstd{0.22} & 45.66\pmstd{1.39} \\
w/o SAM & 78.08\pmstd{0.02} & 64.45\pmstd{0.04} & 13.94\pmstd{0.01} & 26.74\pmstd{0.05} & 79.67\pmstd{0.01} & 64.61\pmstd{0.04} & 13.59\pmstd{0.01} & 27.97\pmstd{0.05} & 76.26\pmstd{0.03} & 56.46\pmstd{0.10} & 16.19\pmstd{0.01} & 36.60\pmstd{0.12} \\
w/o PGE & 78.83\pmstd{0.02} & 63.90\pmstd{0.10} & 13.80\pmstd{0.01} & 27.06\pmstd{0.09} & 80.05\pmstd{0.04} & 64.28\pmstd{0.01} & 13.38\pmstd{0.03} & 28.10\pmstd{0.02} & 76.68\pmstd{0.07} & 56.33\pmstd{0.12} & 15.97\pmstd{0.06} & 36.91\pmstd{0.23} \\
w/o PI-BMVA & 78.25\pmstd{0.12} & 62.18\pmstd{0.08} & 14.19\pmstd{0.07} & 28.97\pmstd{0.04} & 80.01\pmstd{0.04} & 64.13\pmstd{0.02} & 13.41\pmstd{0.04} & 28.03\pmstd{0.05} & 76.65\pmstd{0.11} & 56.21\pmstd{0.07} & 15.93\pmstd{0.05} & 36.62\pmstd{0.04} \\
w/o training aug & 78.84\pmstd{0.03} & 64.42\pmstd{0.04} & 13.68\pmstd{0.02} & 26.73\pmstd{0.05} & 79.93\pmstd{0.01} & 64.21\pmstd{0.02} & 13.48\pmstd{0.01} & 28.18\pmstd{0.01} & 76.70\pmstd{0.02} & 56.17\pmstd{0.05} & 16.04\pmstd{0.02} & 36.86\pmstd{0.16} \\
\rowcolor{oursbg}\textbf{AdaBAT} & \textbf{78.88}\pmstd{0.03} & \textbf{64.52}\pmstd{0.05} & \textbf{13.65}\pmstd{0.02} & \textbf{26.57}\pmstd{0.06} & \textbf{80.11}\pmstd{0.02} & \textbf{64.69}\pmstd{0.01} & \textbf{13.34}\pmstd{0.01} & \textbf{27.85}\pmstd{0.02} & \textbf{76.78}\pmstd{0.15} & \textbf{56.72}\pmstd{0.49} & \textbf{15.89}\pmstd{0.15} & \textbf{36.46}\pmstd{0.60} \\
\bottomrule
\end{tabular}
\end{adjustbox}
\end{table*}

\subsection{Ablation Study}
\label{subsec:ablation}

\subsubsection{Module Ablation}
CFE, APH, SAM, PGE, PI-BMVA, and the training augmentation are removed in turn. As shown in Table~\ref{tab:ablation_merged}, removing any of them degrades all metrics under the three protocols, which verifies their effectiveness. Meanwhile, different modules take effect under different protocols. CFE and PI-BMVA mainly affect long-term prediction on seen videos. On DSAV360, removing them lowers the \mbox{IoU-L} on seen videos by 3.5\% and 11.4\%, respectively. By contrast, APH and the training augmentation contribute most under the unseen-video and cross-dataset protocols. Without APH, the \mbox{IoU-L} drops by 8.1\% on the unseen videos of DSAV360 and by 16.0\% on MM22 under the cross-dataset protocol. Unlike these modules, SAM and PGE contribute consistently under all three protocols. Removing SAM lowers the \mbox{IoU-S} by 0.39 to 0.97, and removing PGE lowers the \mbox{IoU-L} by 0.39 to 0.80.

These differences stem from what prediction relies on. On seen videos, long-term prediction relies on scene position information gated by CFE and on the visual representation from PI-BMVA. In unseen scenes, the coverage-aware decision further corrects the initial prediction, reducing the influence of the visual cues from PI-BMVA. Designed for unseen scenes, this decision and the training augmentation thus contribute most under the other two protocols. By contrast, SAM and PGE exploit the early cues of eye movements and the user preferences, which depend on neither scenes nor protocols.

\begin{table}[!t]
\centering
\caption{Ablation of PI-BMVA in IoU-L.}
\label{tab:bmva_ablation}
\renewcommand{\arraystretch}{1.0}
\setlength{\tabcolsep}{6pt}
\begin{tabular}{lccc}
\toprule
Variant & Seen & Unseen & Cross \\
\midrule
\multicolumn{4}{c}{\textit{MMSys18}} \\
\midrule
CP-360 saliency~\cite{cheng2018cube} & 34.63\pmstd{0.21} & \textbf{33.78}\pmstd{0.10} & 28.35\pmstd{0.17} \\
w/o IoR & 33.73\pmstd{0.38} & 33.59\pmstd{0.18} & 28.14\pmstd{0.10} \\
w/o motion prior & 32.08\pmstd{0.20} & 33.31\pmstd{0.23} & 27.90\pmstd{0.11} \\
\rowcolor{oursbg}\textbf{AdaBAT} & \textbf{34.70}\pmstd{0.23} & 33.71\pmstd{0.21} & \textbf{28.46}\pmstd{0.15} \\
\midrule
\multicolumn{4}{c}{\textit{DSAV360}} \\
\midrule
CP-360 saliency~\cite{cheng2018cube} & \textbf{44.91}\pmstd{0.05} & 40.57\pmstd{0.07} & 38.39\pmstd{0.32} \\
w/o IoR & 44.50\pmstd{0.05} & 40.54\pmstd{0.08} & 38.33\pmstd{0.10} \\
w/o motion prior & 44.05\pmstd{0.11} & 40.39\pmstd{0.06} & 38.17\pmstd{0.17} \\
\rowcolor{oursbg}\textbf{AdaBAT} & 44.82\pmstd{0.13} & \textbf{40.65}\pmstd{0.04} & \textbf{38.45}\pmstd{0.10} \\
\midrule
\multicolumn{4}{c}{\textit{MM22}} \\
\midrule
CP-360 saliency~\cite{cheng2018cube} & \textbf{64.54}\pmstd{0.05} & \textbf{64.77}\pmstd{0.03} & 56.68\pmstd{0.53} \\
w/o IoR & 64.01\pmstd{0.07} & 64.49\pmstd{0.03} & 56.65\pmstd{0.40} \\
w/o motion prior & 63.25\pmstd{0.05} & 64.25\pmstd{0.03} & 56.43\pmstd{0.21} \\
\rowcolor{oursbg}\textbf{AdaBAT} & 64.52\pmstd{0.05} & 64.69\pmstd{0.01} & \textbf{56.72}\pmstd{0.49} \\
\bottomrule
\end{tabular}
\end{table}

\begin{figure}[!t]
\centering
\includegraphics[width=\linewidth]{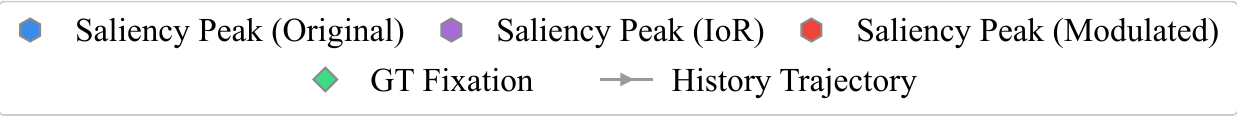}\\[1pt]
\includegraphics[width=\linewidth]{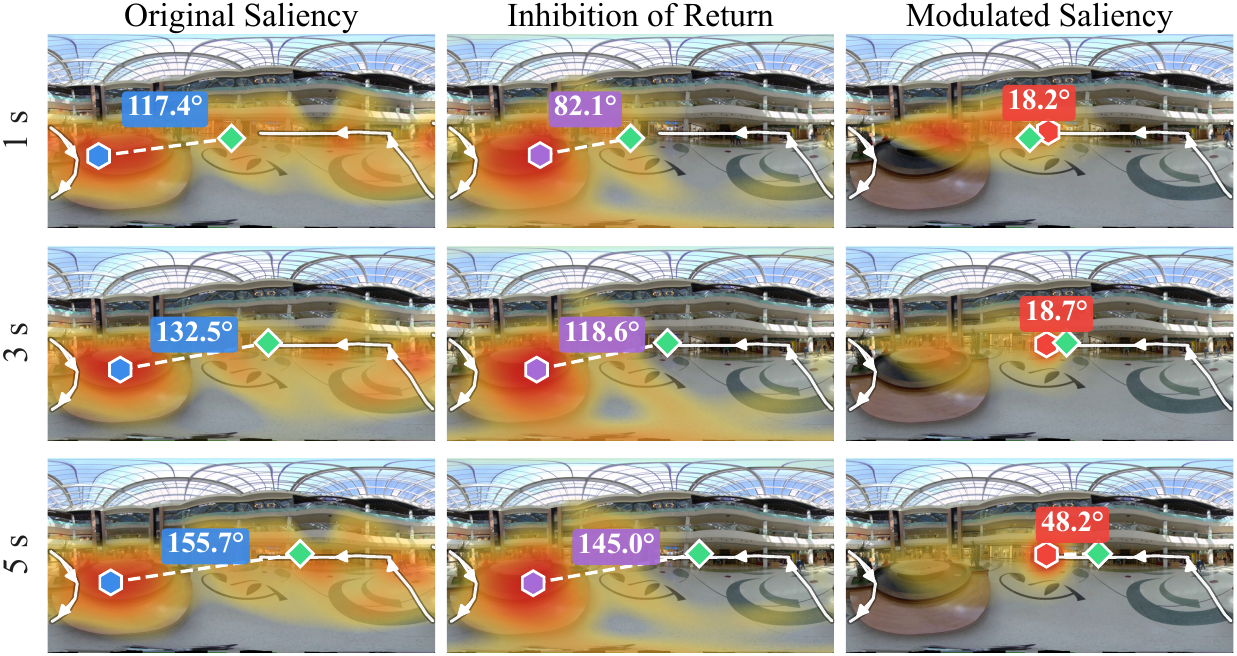}
\caption{Saliency maps before and after the modulation of PI-BMVA.}
\label{fig:modulation}
\end{figure}

\subsubsection{Analysis of PI-BMVA}
In PI-BMVA, the motion prior and the IoR term are removed in turn, and the saliency model is changed from PAVER to CP-360~\cite{cheng2018cube}. As shown in Table~\ref{tab:bmva_ablation}, removing either term lowers the \mbox{IoU-L} in all settings. On the seen videos of MMSys18, the drops reach 7.6\% and 2.8\% for the motion prior and the IoR term, respectively. By contrast, changing the saliency model alters the \mbox{IoU-L} by at most 0.11.

Fig.~\ref{fig:modulation} further visualizes the effect of the two terms on one sequence at 1~s, 3~s, and 5~s. The peak of the original saliency map is 117.4\textdegree{} to 155.7\textdegree{} away from the ground-truth fixation. With the IoR term, the viewed regions are suppressed, and this deviation becomes 82.1\textdegree{} to 145.0\textdegree{}. The motion prior further confines the saliency to the range that the head can reach. The deviation then decreases to 18.2\textdegree{} and 18.7\textdegree{} at 1~s and 3~s, and is only 48.2\textdegree{} at 5~s. Thus, the IoR term excludes the viewed content, and the motion prior selects the content within reach. Moreover, both terms are derived from the viewing history and the physical laws of head movements rather than from the saliency map. Their gains thus hold under all three protocols, and AdaBAT is insensitive to the choice of the saliency model.

\begin{figure}[!t]
\centering
\subfloat[]{\includegraphics[width=0.325\linewidth]{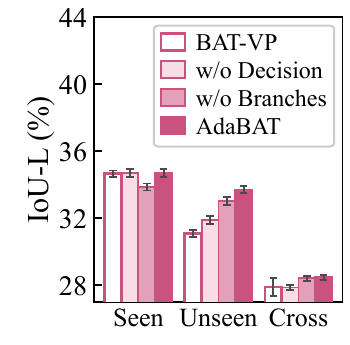}\label{fig:aph_ablation_a}}\hfil
\subfloat[]{\includegraphics[width=0.325\linewidth]{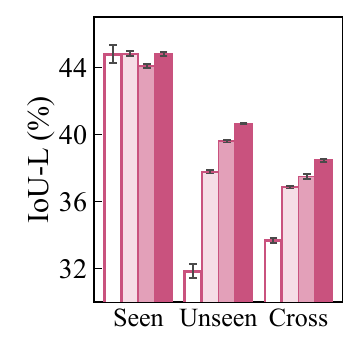}\label{fig:aph_ablation_b}}\hfil
\subfloat[]{\includegraphics[width=0.325\linewidth]{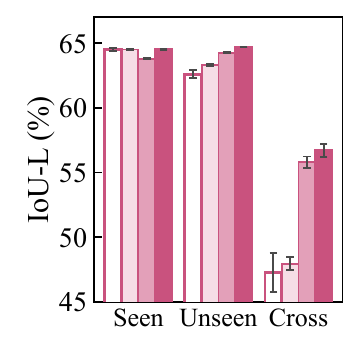}\label{fig:aph_ablation_c}}
\caption{Ablation of APH in IoU-L. (a) MMSys18. (b) DSAV360. (c) MM22.}
\label{fig:aph_ablation}
\end{figure}

\begin{figure}[!t]
\centering
\includegraphics[width=\linewidth]{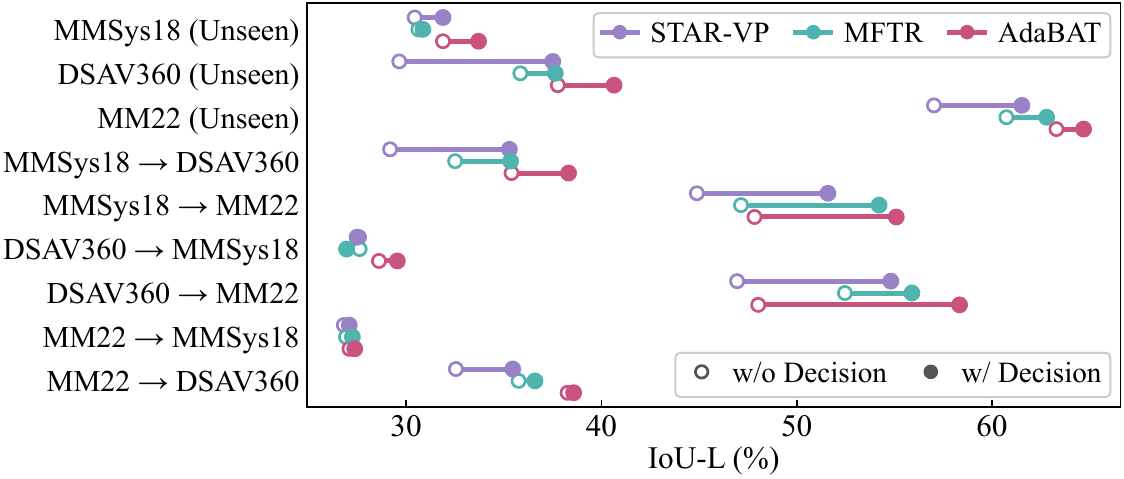}
\caption{IoU-L with and without the coverage-aware decision.}
\label{fig:plugin}
\end{figure}

\subsubsection{Analysis of APH}
To examine how APH adapts to seen and unseen scenes, Fig.~\ref{fig:aph_ablation} compares the variants without each of its two designs. Without branch fusion, the \mbox{IoU-L} on seen videos falls below that of BAT-VP on all datasets. By contrast, removing the coverage-aware decision hardly affects seen videos. However, its removal lowers the \mbox{IoU-L} by 7.1\% on the unseen videos of DSAV360 and by 15.5\% on MM22 under the cross-dataset protocol. These results reflect how familiarity controls APH. Branch fusion weights the absolute branch by familiarity, so scene position information takes effect on seen videos. Triggered only at low familiarity, the coverage-aware decision covers both the staying and moving states.

As the coverage-aware decision is independent of the network structure, it is further applied to \mbox{STAR-VP} and MFTR in Fig.~\ref{fig:plugin}. It substantially improves their \mbox{IoU-L} in most unseen-video and cross-dataset settings. For instance, the \mbox{IoU-L} of \mbox{STAR-VP} on the unseen videos of DSAV360 increases by 26.5\%. Hence, the decision is broadly applicable, yet both methods remain less accurate than AdaBAT even with it.

\begin{figure}[!t]
\centering
\includegraphics[width=0.75\linewidth]{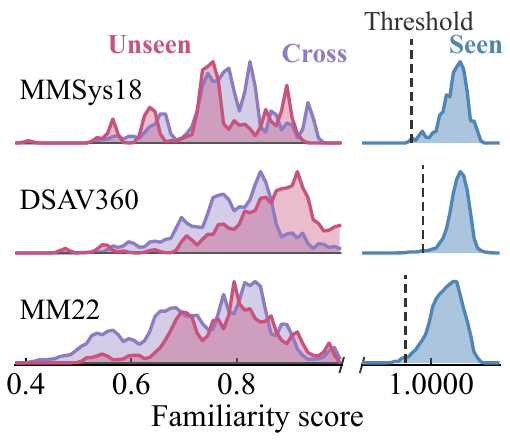}
\caption{Distribution of the raw familiarity.}
\label{fig:familiarity}
\end{figure}

\begin{figure}[!t]
\centering
\subfloat[]{\includegraphics[width=0.414\linewidth]{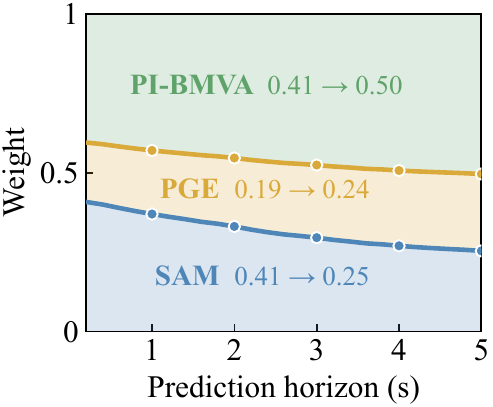}\label{fig:weights_a}}\hfil
\subfloat[]{\includegraphics[width=0.566\linewidth]{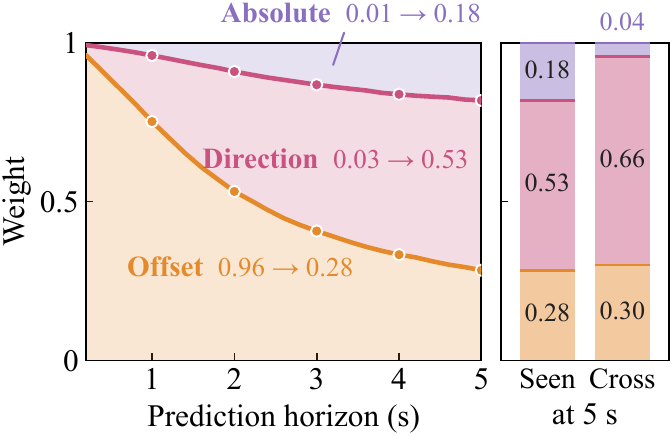}\label{fig:weights_b}}
\caption{(a) Gating weights of TVF. (b) Branch weights of APH.}
\label{fig:weights}
\end{figure}

\subsubsection{Analysis of Familiarity and Adaptive Weights}
As scene adaptation relies on reliable familiarity estimation, Fig.~\ref{fig:familiarity} plots the raw familiarity of the test windows under the three protocols. On seen videos, the raw familiarity is concentrated near 1, and about 99\% of the windows are above the threshold. Under the other two protocols, it ranges from 0.40 to 0.997 and always stays below the threshold. CFE can thus reliably distinguish seen scenes from unseen scenes without any labels.

Moreover, the learned weights of TVF and APH adapt to both the prediction horizon and the scene, as shown in Fig.~\ref{fig:weights}. In TVF, the weight of PI-BMVA gradually exceeds that of SAM. In APH, the weight of the offset branch drops from 0.96 to 0.28, and the direction branch becomes dominant. Across scenes, the weight of the absolute branch rises to 0.18 on seen videos but never exceeds 0.05 under the cross-dataset protocol. The horizon adaptation follows from the weakening of motion cues and the growing displacement of the viewport.

\begin{figure}[!t]
\centering
\subfloat[]{\makebox[\linewidth][l]{\includegraphics[width=0.804\linewidth]{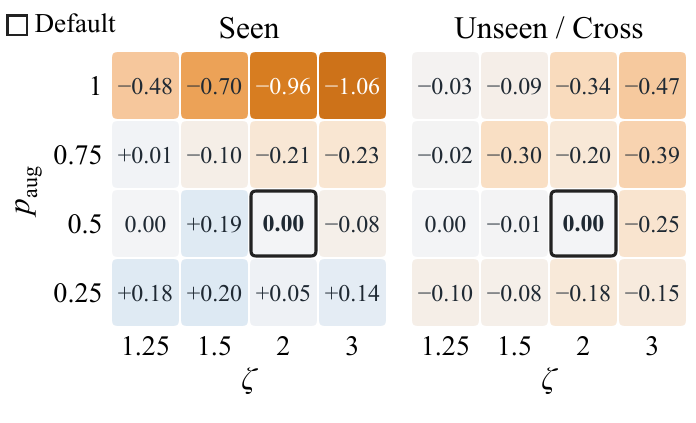}}\label{fig:sensitivity_a}}\\[-2pt]
\subfloat[]{\includegraphics[width=\linewidth]{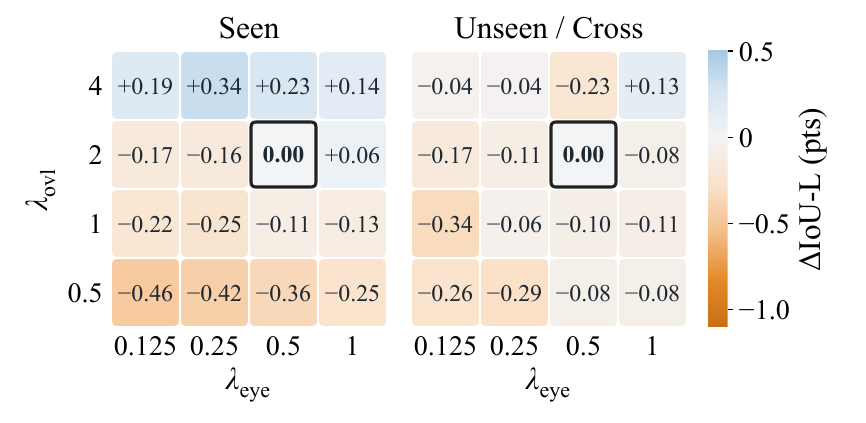}\label{fig:sensitivity_b}}
\caption{Change in IoU-L. (a) Training augmentation. (b) Loss weights.}
\label{fig:sensitivity}
\end{figure}

\subsubsection{Hyperparameter Sensitivity Analysis}
\label{subsubsec:sensitivity}
To examine the sensitivity of AdaBAT to hyperparameters, grid experiments are conducted around the default setting. The probability $p_{\mathrm{aug}}$ and the upper bound $\zeta$ of the displacement scaling factor are varied for the augmentation, and $\lambda_{\mathrm{ovl}}$ and $\lambda_{\mathrm{eye}}$ for the loss. As shown in Fig.~\ref{fig:sensitivity}, the average \mbox{IoU-L} under the unseen-video and cross-dataset protocols changes by no more than 0.47 in all 32 combinations. This change is markedly smaller than the average margin of 2.72 over the second-best method under these two protocols. On seen videos, the \mbox{IoU-L} drops by 0.48 to 1.06 only at $p_{\mathrm{aug}}=1$ and rises gradually as $\lambda_{\mathrm{ovl}}$ increases.

This stability originates from adjusting the reliance on scene position information by content familiarity. This adjustment only needs samples of both high and low familiarity, and their ratio is not critical. The only exception is $p_{\mathrm{aug}}=1$, which leaves no high-familiarity sample for exploiting scene position information on seen videos. Meanwhile, the loss weights only rebalance the training objective, so a larger $\lambda_{\mathrm{ovl}}$ raises the IoU gradually. Thus, these hyperparameters need no careful tuning.

\section{Conclusion}
\label{sec:conclusion}
This paper addresses the degradation of existing viewport prediction methods on unseen videos and across datasets. Based on the behavioral patterns from a preliminary study, AdaBAT is proposed for scene-adaptive long-term viewport prediction. In viewer-centric coordinates, PGE and PI-BMVA extract user preferences and visual cues without relying on specific scenes. Guided by the familiarity from CFE, APH lets scene position information take effect only in familiar scenes. In unseen scenes, it determines the final output by maximizing the expected viewport overlap. Experiments on three datasets show that AdaBAT maintains its accuracy on seen videos. Under the unseen-video and cross-dataset protocols, it achieves higher long-term accuracy than seven representative methods. Compared with BAT-VP, its \mbox{IoU-L} and \mbox{OD-L} improve by 12.6\% and 7.2\% on average, respectively. Moreover, AdaBAT has only 5.76~M parameters, and its latency of about 10~ms allows real-time prediction. Ablation studies further verify the effectiveness of each module and highlight the importance of familiarity-driven adaptive prediction for generalization.

\bibliographystyle{IEEEtran}
\bibliography{AdaBAT_refs}

\begin{thebibliography}{10}
\providecommand{\url}[1]{#1}
\csname url@samestyle\endcsname
\providecommand{\newblock}{\relax}
\providecommand{\bibinfo}[2]{#2}
\providecommand{\BIBentrySTDinterwordspacing}{\spaceskip=0pt\relax}
\providecommand{\BIBentryALTinterwordstretchfactor}{4}
\providecommand{\BIBentryALTinterwordspacing}{\spaceskip=\fontdimen2\font plus
\BIBentryALTinterwordstretchfactor\fontdimen3\font minus \fontdimen4\font\relax}
\providecommand{\BIBforeignlanguage}[2]{{%
\expandafter\ifx\csname l@#1\endcsname\relax
\typeout{** WARNING: IEEEtran.bst: No hyphenation pattern has been}%
\typeout{** loaded for the language `#1'. Using the pattern for}%
\typeout{** the default language instead.}%
\else
\language=\csname l@#1\endcsname
\fi
#2}}
\providecommand{\BIBdecl}{\relax}
\BIBdecl

\bibitem{wang2025immersive}
H.~Wang, H.~Dong, and A.~{El Saddik}, ``Immersive multimedia communication: State-of-the-art on extended reality streaming,'' \emph{ACM Trans. Multimedia Comput., Commun., Appl.}, vol.~21, no.~7, 2025, {Art.} no. 190.

\bibitem{zhu2024bere}
H.~Zhu, C.~Wang, V.~R. Darmanola, H.~Guo, W.~Jin, and M.~Li, ``{Bere}: A novel video recommender system for virtual reality using human behavioral signals,'' in \emph{Proc. 30th Annu. Int. Conf. Mobile Comput. Netw.}, 2024, pp. 770--784.

\bibitem{yaqoob2020survey}
A.~Yaqoob, T.~Bi, and G.-M. Muntean, ``A survey on adaptive {$360^{\circ}$} video streaming: Solutions, challenges and opportunities,'' \emph{IEEE Commun. Surveys Tuts.}, vol.~22, no.~4, pp. 2801--2838, 4th Quart., 2020.

\bibitem{gao2024starvp}
B.~Gao \emph{et~al.}, ``{STAR-VP}: Improving long-term viewport prediction in {$360^{\circ}$} videos via space-aligned and time-varying fusion,'' in \emph{Proc. 32nd ACM Int. Conf. Multimedia}, 2024, pp. 5556--5565.

\bibitem{zhang2025optimizing}
L.~Zhang \emph{et~al.}, ``Optimizing mobile-friendly viewport prediction for live 360-degree video streaming,'' \emph{IEEE Trans. Mobile Comput.}, vol.~24, no.~10, pp. 10\,441--10\,455, 2025.

\bibitem{sidhu2024lcr360}
J.~S. Sidhu and A.~Bentaleb, ``{LCR360}: Efficient head movement prediction and viewport sharing in {$360^{\circ}$} video streaming,'' in \emph{Proc. 30th Annu. Int. Conf. Mobile Comput. Netw.}, 2024, pp. 2084--2090.

\bibitem{vandamme2022machine}
S.~{Van Damme}, M.~{Torres Vega}, and F.~{De Turck}, ``Machine learning based content-agnostic viewport prediction for 360-degree video,'' \emph{ACM Trans. Multimedia Comput., Commun., Appl.}, vol.~18, no.~2, 2022, {Art.} no. 50.

\bibitem{li2023spherical}
J.~Li, L.~Han, C.~Zhang, Q.~Li, and Z.~Liu, ``Spherical convolution empowered viewport prediction in 360 video multicast with limited {FoV} feedback,'' \emph{ACM Trans. Multimedia Comput., Commun., Appl.}, vol.~19, no.~1, 2023, {Art.} no. 3.

\bibitem{nguyen2018attention}
A.~Nguyen, Z.~Yan, and K.~Nahrstedt, ``Your attention is unique: Detecting 360-degree video saliency in head-mounted display for head movement prediction,'' in \emph{Proc. 26th ACM Int. Conf. Multimedia}, 2018, pp. 1190--1198.

\bibitem{rondon2022track}
M.~F. {Romero Rond{\'o}n}, L.~Sassatelli, R.~Aparicio-Pardo, and F.~Precioso, ``{TRACK}: A new method from a re-examination of deep architectures for head motion prediction in {$360^{\circ}$} videos,'' \emph{IEEE Trans. Pattern Anal. Mach. Intell.}, vol.~44, no.~9, pp. 5681--5699, Sep. 2022.

\bibitem{zhang2023tile}
Z.~Zhang \emph{et~al.}, ``Tile classification based viewport prediction with multi-modal fusion transformer,'' in \emph{Proc. 31st ACM Int. Conf. Multimedia}, 2023, pp. 3560--3568.

\bibitem{chen2026batvp}
P.~Chen, H.~Zhu, W.~Li, D.~Yang, Y.~Wang, and Y.~Li, ``{BAT-VP}: Behavior-aware temporal--visual modeling for long-term viewport prediction in {$360^{\circ}$} videos,'' in \emph{Proc. 34th ACM Int. Conf. Multimedia}, 2026, pp. 583--592.

\bibitem{wu2024netllm}
D.~Wu \emph{et~al.}, ``{NetLLM}: Adapting large language models for networking,'' in \emph{Proc. ACM SIGCOMM Conf.}, 2024, pp. 661--678.

\bibitem{zhou2025multiscale}
H.~Zhou, F.~Zhao, and C.~Li, ``Multi-scale historical trajectory decomposition for viewport prediction in 360-degree videos,'' \emph{ACM Trans. Multimedia Comput., Commun., Appl.}, vol.~21, no.~12, 2025, {Art.} no. 352.

\bibitem{ban2018cub360}
Y.~Ban, L.~Xie, Z.~Xu, X.~Zhang, Z.~Guo, and Y.~Wang, ``{CUB360}: Exploiting cross-users behaviors for viewport prediction in 360 video adaptive streaming,'' in \emph{Proc. IEEE Int. Conf. Multimedia Expo}, 2018, pp. 1--6.

\bibitem{nasrabadi2020clustering}
A.~T. Nasrabadi, A.~Samiei, and R.~Prakash, ``Viewport prediction for {$360^{\circ}$} videos: A clustering approach,'' in \emph{Proc. 30th ACM Workshop Netw. Oper. Syst. Support Digit. Audio Video}, 2020, pp. 34--39.

\bibitem{li2026scanpath}
M.~Li, K.~Fan, and K.~Ma, ``Scanpath prediction in panoramic videos via expected code length minimization,'' \emph{IEEE Trans. Pattern Anal. Mach. Intell.}, vol.~48, no.~10, pp. 12\,260--12\,275, Oct. 2026.

\bibitem{geirhos2020shortcut}
R.~Geirhos \emph{et~al.}, ``Shortcut learning in deep neural networks,'' \emph{Nature Mach. Intell.}, vol.~2, no.~11, pp. 665--673, Nov. 2020.

\bibitem{rondon2021hemog}
M.~F. {Romero Rond{\'o}n}, D.~Zanca, S.~Melacci, M.~Gori, and L.~Sassatelli, ``{HeMoG}: A white-box model to unveil the connection between saliency information and human head motion in virtual reality,'' in \emph{Proc. IEEE Int. Conf. Artif. Intell. Virtual Reality}, 2021, pp. 10--18.

\bibitem{sidenmark2019eye}
L.~Sidenmark and H.~Gellersen, ``Eye, head and torso coordination during gaze shifts in virtual reality,'' \emph{ACM Trans. Comput.-Hum. Interact.}, vol.~27, no.~1, 2019, {Art.} no. 4.

\bibitem{jin2022where}
Y.~Jin, J.~Liu, F.~Wang, and S.~Cui, ``Where are you looking?: A large-scale dataset of head and gaze behavior for 360-degree videos and a pilot study,'' in \emph{Proc. 30th ACM Int. Conf. Multimedia}, 2022, pp. 1025--1034.

\bibitem{david2018dataset}
E.~J. David, J.~Guti{\'e}rrez, A.~Coutrot, M.~{Perreira Da Silva}, and P.~{Le Callet}, ``A dataset of head and eye movements for {$360^{\circ}$} videos,'' in \emph{Proc. 9th ACM Multimedia Syst. Conf.}, 2018, pp. 432--437.

\bibitem{bernal2023dsav360}
E.~Bernal-Berdun \emph{et~al.}, ``{D-SAV360}: A dataset of gaze scanpaths on {$360^{\circ}$} ambisonic videos,'' \emph{IEEE Trans. Vis. Comput. Graphics}, vol.~29, no.~11, pp. 4350--4360, Nov. 2023.

\bibitem{chen2021sparkle}
J.~Chen, X.~Luo, M.~Hu, D.~Wu, and Y.~Zhou, ``{Sparkle}: User-aware viewport prediction in 360-degree video streaming,'' \emph{IEEE Trans. Multimedia}, vol.~23, pp. 3853--3866, 2021.

\bibitem{xu2018gaze}
Y.~Xu \emph{et~al.}, ``Gaze prediction in dynamic {$360^{\circ}$} immersive videos,'' in \emph{Proc. IEEE/CVF Conf. Comput. Vis. Pattern Recognit.}, 2018, pp. 5333--5342.

\bibitem{wu2020spherical}
C.~Wu, R.~Zhang, Z.~Wang, and L.~Sun, ``A spherical convolution approach for learning long term viewport prediction in 360 immersive video,'' in \emph{Proc. AAAI Conf. Artif. Intell.}, vol.~34, no.~1, 2020, pp. 14\,003--14\,010.

\bibitem{adhuran2024efficient}
J.~Adhuran and M.~G. Martini, ``Efficient viewport prediction and tiling schemes for 360 degree video streaming,'' in \emph{Proc. 15th ACM Multimedia Syst. Conf.}, 2024, pp. 374--380.

\bibitem{chopra2021parima}
L.~Chopra, S.~Chakraborty, A.~Mondal, and S.~Chakraborty, ``{PARIMA}: Viewport adaptive 360-degree video streaming,'' in \emph{Proc. Web Conf.}, 2021, pp. 2379--2391.

\bibitem{guo2024proposal}
Y.~Guo \emph{et~al.}, ``Proposal with alignment: A bi-directional transformer for {$360^{\circ}$} video viewport proposal,'' \emph{IEEE Trans. Circuits Syst. Video Technol.}, vol.~34, no.~11, pp. 11\,423--11\,437, Nov. 2024.

\bibitem{xu2024panonut360}
Y.~Xu, J.~Du, J.~Wang, Y.~Ning, S.~Zhou, and Y.~Cao, ``{Panonut360}: A head and eye tracking dataset for panoramic video,'' in \emph{Proc. 15th ACM Multimedia Syst. Conf.}, 2024, pp. 319--325.

\bibitem{zhu2022viewing}
Y.~Zhu, G.~Zhai, Y.~Yang, H.~Duan, X.~Min, and X.~Yang, ``Viewing behavior supported visual saliency predictor for 360 degree videos,'' \emph{IEEE Trans. Circuits Syst. Video Technol.}, vol.~32, no.~7, pp. 4188--4201, Jul. 2022.

\bibitem{zhang2018saliency}
Z.~Zhang, Y.~Xu, J.~Yu, and S.~Gao, ``Saliency detection in {$360^{\circ}$} videos,'' in \emph{Proc. Eur. Conf. Comput. Vis.}, 2018, pp. 504--520.

\bibitem{yun2022panoramic}
H.~Yun, S.~Lee, and G.~Kim, ``Panoramic vision transformer for saliency detection in {$360^{\circ}$} videos,'' in \emph{Proc. Eur. Conf. Comput. Vis.}, 2022, pp. 422--439.

\bibitem{baek2020sali360}
D.~Baek, H.~Kang, and J.~Ryoo, ``{SALI360}: Design and implementation of saliency based video compression for {$360^{\circ}$} video streaming,'' in \emph{Proc. 11th ACM Multimedia Syst. Conf.}, 2020, pp. 141--152.

\bibitem{ozcinar2019visual}
C.~Ozcinar, J.~Cabrera, and A.~Smolic, ``Visual attention-aware omnidirectional video streaming using optimal tiles for virtual reality,'' \emph{IEEE J. Emerg. Sel. Topics Circuits Syst.}, vol.~9, no.~1, pp. 217--230, Mar. 2019.

\bibitem{qiao2021viewport}
M.~Qiao, M.~Xu, Z.~Wang, and A.~Borji, ``Viewport-dependent saliency prediction in {$360^{\circ}$} video,'' \emph{IEEE Trans. Multimedia}, vol.~23, pp. 748--760, 2021.

\bibitem{boccignone2004modelling}
G.~Boccignone and M.~Ferraro, ``Modelling gaze shift as a constrained random walk,'' \emph{Phys. A, Stat. Mech. Appl.}, vol. 331, no. 1--2, pp. 207--218, Jan. 2004.

\bibitem{zanca2020gravitational}
D.~Zanca, S.~Melacci, and M.~Gori, ``Gravitational laws of focus of attention,'' \emph{IEEE Trans. Pattern Anal. Mach. Intell.}, vol.~42, no.~12, pp. 2983--2995, Dec. 2020.

\bibitem{rondon2020unified}
M.~F. {Romero Rond{\'o}n}, L.~Sassatelli, R.~Aparicio-Pardo, and F.~Precioso, ``A unified evaluation framework for head motion prediction methods in {$360^{\circ}$} videos,'' in \emph{Proc. 11th ACM Multimedia Syst. Conf.}, 2020, pp. 279--284.

\bibitem{sun2022ood}
Y.~Sun, Y.~Ming, X.~Zhu, and Y.~Li, ``Out-of-distribution detection with deep nearest neighbors,'' in \emph{Proc. 39th Int. Conf. Mach. Learn.}, vol. 162, 2022, pp. 20\,827--20\,840.

\bibitem{page1999pagerank}
L.~Page, S.~Brin, R.~Motwani, and T.~Winograd, ``The {PageRank} citation ranking: Bringing order to the {Web},'' Stanford InfoLab, Stanford, CA, USA, Tech. Rep. 1999-66, 1999.

\bibitem{nowozin2014optimal}
S.~Nowozin, ``Optimal decisions from probabilistic models: The intersection-over-union case,'' in \emph{Proc. IEEE Conf. Comput. Vis. Pattern Recognit.}, 2014, pp. 548--555.

\bibitem{ahmed2015optimizing}
F.~Ahmed, D.~Tarlow, and D.~Batra, ``Optimizing expected intersection-over-union with candidate-constrained {CRFs},'' in \emph{Proc. IEEE Int. Conf. Comput. Vis.}, 2015, pp. 1850--1858.

\bibitem{he2016deep}
K.~He, X.~Zhang, S.~Ren, and J.~Sun, ``Deep residual learning for image recognition,'' in \emph{Proc. IEEE Conf. Comput. Vis. Pattern Recognit.}, 2016, pp. 770--778.

\bibitem{deng2009imagenet}
J.~Deng, W.~Dong, R.~Socher, L.-J. Li, K.~Li, and L.~Fei-Fei, ``{ImageNet}: A large-scale hierarchical image database,'' in \emph{Proc. IEEE Conf. Comput. Vis. Pattern Recognit.}, 2009, pp. 248--255.

\bibitem{cheng2018cube}
H.-T. Cheng, C.-H. Chao, J.-D. Dong, H.-K. Wen, T.-L. Liu, and M.~Sun, ``Cube padding for weakly-supervised saliency prediction in {$360^{\circ}$} videos,'' in \emph{Proc. IEEE/CVF Conf. Comput. Vis. Pattern Recognit.}, 2018, pp. 1420--1429.

\end{thebibliography}

\begin{IEEEbiography}[{\includegraphics[
    width=1in,height=1.25in,clip,keepaspectratio
    ]{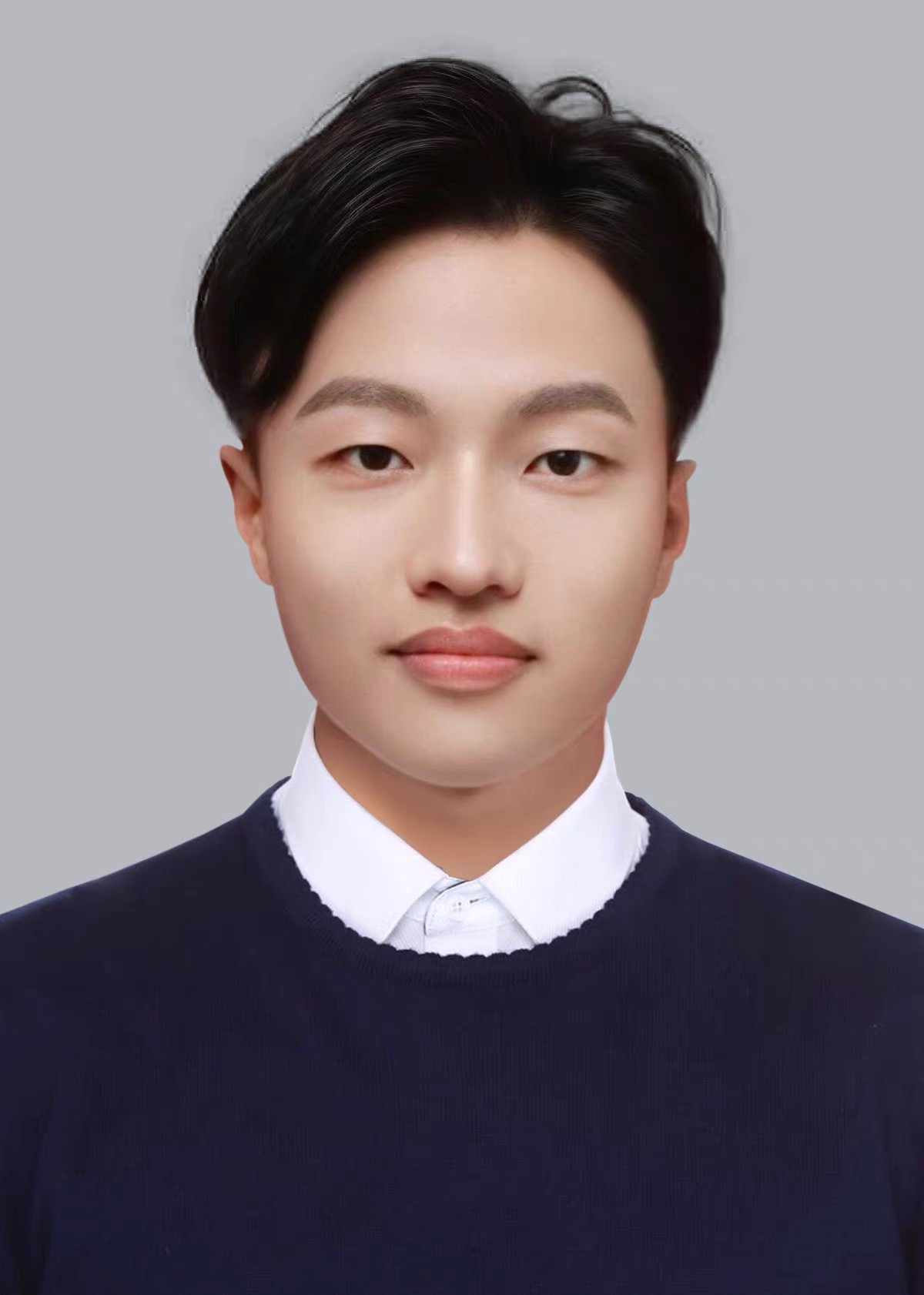}}]{Peiyang Chen} (Student Member, IEEE) received the M.S. degree from Fuzhou University, Fuzhou, 
China. He is currently pursuing the Ph.D. degree with the 
Department of Computer Science, Georgia State University, 
Atlanta, GA, USA. His research interests include 360-degree 
video viewport prediction and privacy protection for large 
language models.
\end{IEEEbiography}

\begin{IEEEbiography}[{\includegraphics[
    width=1in,height=1.25in,clip,keepaspectratio
    ]{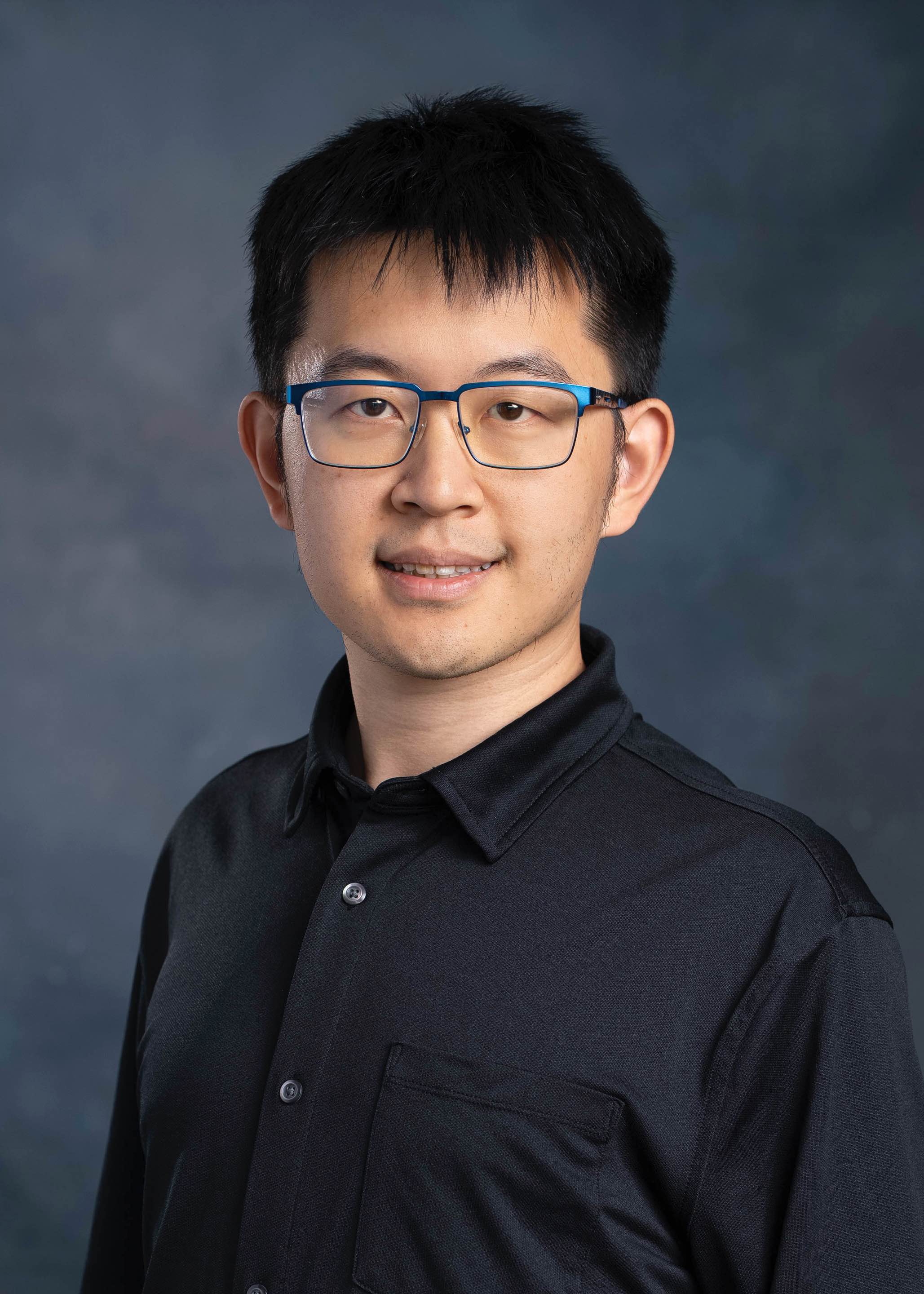}}]{Huadi Zhu}
is a tenure-track assistant professor in the Department of Computer Science at Georgia State University. He received his Ph.D. from the University of Texas at Arlington and his M.S. from the University of Florida. His research focuses on mobile security, mobile AI, and human-computer interaction. His research has been published in prestigious security and networking venues, including NDSS, CCS, MobiCom, UbiComp, and SenSys. He has served as a guest editor for MDPI Electronics journal and a TPC member of multiple conferences such as NDSS, ACM MM, ICDCS, and IMNS.
\end{IEEEbiography}

\begin{IEEEbiography}[{\includegraphics[
    width=1in,height=1.25in,clip,keepaspectratio
    ]{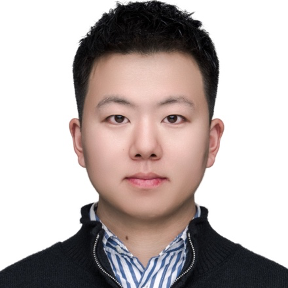}}]{Dong Yang} (Student Member, IEEE) received the M.E. degree from the School of Computer and Control Engineering, Yantai University, Yantai, China, in 2023. He is currently pursuing the Ph.D. degree in the Department of Computer Science at Georgia State University, Atlanta, GA, USA.
His research interests encompass the utilization of Generative AI and Distributed AI in wireless communications and intelligent networking.
\end{IEEEbiography}

\begin{IEEEbiography}[{\includegraphics[
    width=1in,height=1.25in,clip,keepaspectratio
    ]{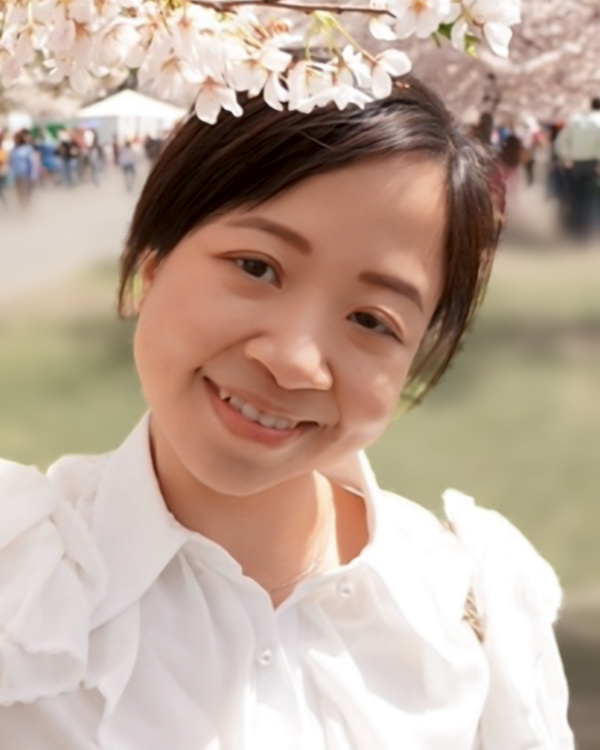}}]{Wei Li} is an Associate Professor in the Department of Computer Science at Georgia State University. She received the Ph.D. degree from The George Washington University in 2016. Her research interests include security and privacy for the Internet of Things and Cyber-Physical Systems, secure and privacy-aware computing, Blockchain, and Game Theory. She has published more than 60 papers. She was elected as one of the 2021 Top 10 Rising Stars in Computer Networking and Communications by N2Women. She has served as the Publication Chair for ICDCS 2023 and a TPC member of multiple conferences such as AAAI, GLOBECOM, and INFOCOM. She is a member of IEEE and ACM.
\end{IEEEbiography}

\begin{IEEEbiography}[{\includegraphics[
    width=1in,height=1.25in,clip,keepaspectratio
    ]{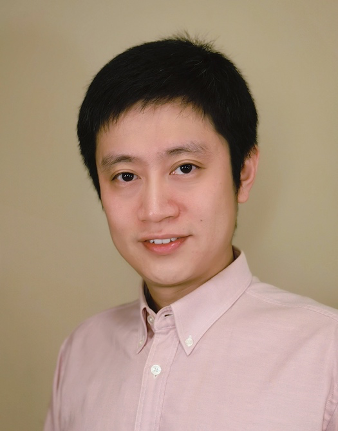}}]{Yue Wang}
(Senior Member, IEEE) received the Ph.D. degree from Beijing University of Posts and Telecommunications, Beijing, China. He is currently an Assistant Professor with the Department of Computer Science, Georgia State University, Atlanta, GA, USA. His research interest lies in machine learning and signal processing for wireless communications. He received the Best Paper Awards at IEEE GLOBECOM 2025 and 2026. He serves as an Associate Editor for the IEEE TRANSACTIONS ON SIGNAL PROCESSING and the IEEE TRANSACTIONS ON COGNITIVE COMMUNICATIONS AND NETWORKING.
\end{IEEEbiography}

\begin{IEEEbiography}[{\includegraphics[
    width=1in,height=1.25in,clip,keepaspectratio
    ]{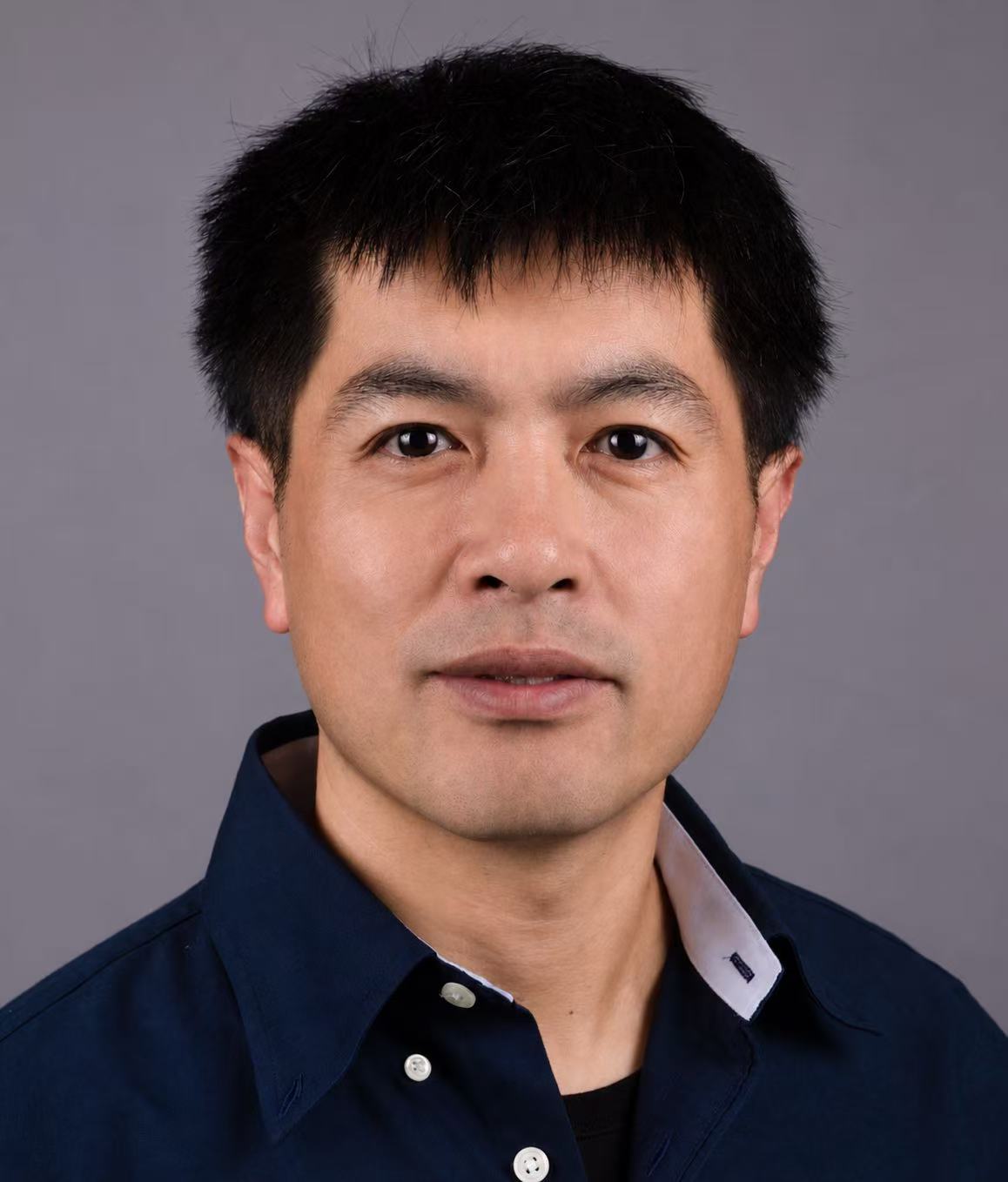}}]{Zhipeng Cai}
(Fellow, IEEE) is a Distinguished University Professor of Computer Science, and Director of the INSPIRE Center at Georgia State University. He received his Ph.D. and M.S. in Computing Science from the University of Alberta. His research spans large language models, machine learning, privacy-preserving computing, high-performance computing, and networking. He has published more than 300 papers that have received over 24,000 citations. He serves as Editor-in-Chief of High-Confidence Computing, Co-Editor-in-Chief of SN Computer Science, and Associate Editor-in-Chief of Big Data Mining and Analytics.
\end{IEEEbiography}

\begin{IEEEbiography}[{\includegraphics[
    width=1in,height=1.25in,clip,keepaspectratio
    ]{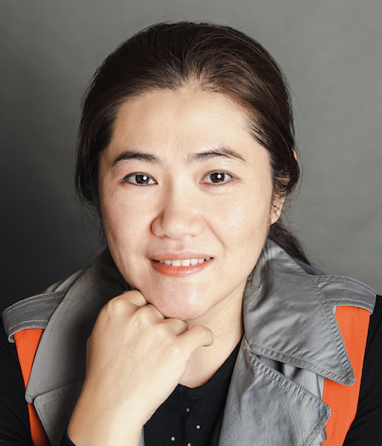}}]{Yingshu Li}
(Fellow, IEEE) received the M.S. and Ph.D. 
degrees in computer science and engineering from the University of Minnesota, Twin Cities. She is currently a Professor with the Department of Computer Science at Georgia State University. Her research interests include AIoT, privacy-aware computing, and wireless networking. She is a recipient of the NSF CAREER Award. She has served 
as an Editor for ACM TRANSACTIONS ON SENSOR NETWORKS, IEEE TRANSACTIONS ON COMPUTERS, IEEE TRANSACTIONS ON NETWORK SCIENCE AND ENGINEERING, and IEEE INTERNET OF THINGS JOURNAL, and as General Chair and Program Chair for numerous international conferences.
\end{IEEEbiography}

\vfill

\end{document}